%% file: main.tex
\documentclass[10pt,twocolumn,letterpaper]{article}

\usepackage[preprint]{cvpr}      
\usepackage{algorithm}
\usepackage{algpseudocode}
\usepackage{colortbl}
\usepackage{booktabs}
\usepackage{booktabs}
\usepackage{amssymb}
\usepackage{pifont}
\input{preamble}

\definecolor{cvprblue}{rgb}{0.21,0.49,0.74}
\usepackage[pagebackref,breaklinks,colorlinks,allcolors=cvprblue]{hyperref}

\def\confName{CVPR}
\def\confYear{2027}

\usepackage{xspace}
\usepackage{titletoc}
\newcommand{\dataset}{NYU-FrodoBots-27K\xspace}

\title{\dataset: A Large-Scale Dataset and Benchmark \\ for Critical Events in Sidewalk Navigation}

\author{Jiahao Ren$^{*}$, Yifei Ma$^{*}$, Aman Sunesh$^{*}$, Ashish Reddy Tummuri, Kamalam Sai Sivakumar\\
Xinhao Liu, Ruixuan Zhang, Chen Feng$^{\dagger}$ and Yongqing Liang$^{\dagger}$ \\
New York University\\
{\tt\small cfeng@nyu.edu and yongqing.liang@nyu.edu}\\
\small{$^{*}$Equal contribution.
  \quad
  $^{\dagger}$Co-corresponding authors.}
}

\makeatletter
\apptocmd{\@maketitle}{%
  \par\noindent\begin{minipage}{\textwidth}
\centering
\includegraphics[width=0.85\textwidth]{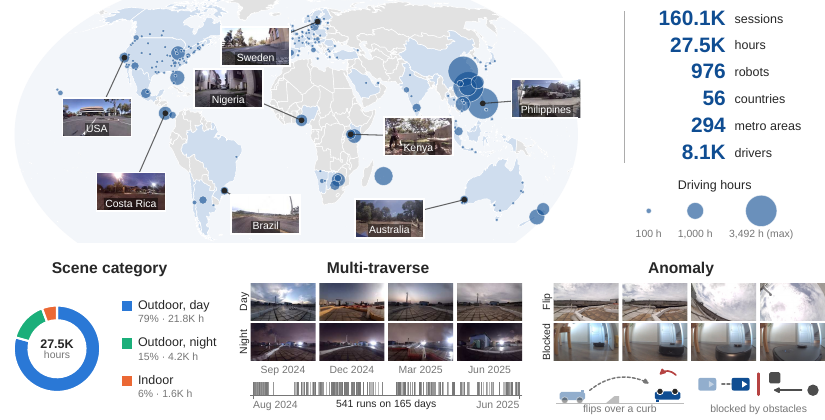}
\vspace{-4mm}
\captionsetup{hypcap=false}
\captionof{figure}{\dataset\ combines diverse real-world robot recordings with human-validated critical-event annotations and cross-date multi-traverse correspondences.
These annotations expose critical interactions within routine driving and link repeated visits to the same physical locations.
The benchmark compares five existing models on flip anticipation and alarm timing.
Upcoming critical events remain difficult to predict, and warnings can be premature or delayed.}
\label{fig:teaser_plot}
  \end{minipage}\par\vspace{12pt}
}{}{\PackageError{teaser}{Unable to attach teaser to title}{}}
\makeatother

\begin{document}
\maketitle
\input{sec/0_abstract}    
\input{sec/1_intro}
\input{sec/2_relatedwork}

\input{sec/3_dataset}

\input{sec/4_benchmark}

\input{sec/5_experiments_new}
\input{sec/6_conclusion}

\section*{Acknowledgments}
This work was supported in part by NSF grants 2514030 and 2238968, as well as NYU IT High Performance Computing resources, services, and staff expertise. 
Additional support was provided by the NVIDIA Academic Grant Program through the use of NVIDIA RTX 6000 Ada GPUs. 
We also thank FrodoBots AI for providing the raw dataset and Michael Cho for his strong support.

\section*{LLM Usage Statement}
OpenAI Codex assisted manuscript organization and language editing, figure and caption refinement, and research-code and data-workflow tasks.
The authors are responsible for all scientific claims, experiments, and reported results.

{
    \small
    \bibliographystyle{ieeenat_fullname}
    \bibliography{refs}
}

\input{sec/X_suppl_2}

\end{document}

%% file: preamble.tex
\usepackage{tikz}
\usetikzlibrary{arrows.meta,positioning,calc,decorations.pathreplacing,shapes.geometric,shapes.misc}

%% file: sec/0_abstract.tex
\begin{abstract}
Reliable navigation for sidewalk robots requires understanding rare events that can interrupt operation in spaces shared with pedestrians.
Large-scale fleets record abundant navigation experience, yet routine driving dominates their logs, leaving rare critical interactions difficult to study systematically.
We present \dataset, a structured multimodal corpus of over 27,000 hours of real-world robot navigation.
Human-validated critical-event annotations connect visual observations with robot commands and physical states, and provide fine-grained labels of interaction context.
Cross-date multi-traverse correspondences enable comparisons of critical interactions with other visits to the same physical locations.
Our video-based benchmark evaluates whether existing models can anticipate critical events from pre-event observations, and complementary temporal diagnostics examine the timing of their warnings.
For flips, the five-model comparison reveals limited anticipation and unreliable warning timing, with premature alarms and delayed responses.
A lightweight probe trained on NYU-FrodoBots-27K using frozen V-JEPA 2 features achieves an AUROC of 0.73 on held-out robots one second before flip onset, and same-location comparisons suggest that this signal is not explained by place identity alone.
These findings motivate assessing event anticipation and warning timing alongside routine navigation performance.
Our project homepage is available at: \url{https://ai4ce.github.io/NYU-FrodoBots-27K/}
\end{abstract}

\vspace{-10pt}

%% file: sec/1_intro.tex
\section{Introduction}
\label{sec:introduction}

Sidewalk robots offer a path toward automating last-mile delivery in spaces shared with pedestrians~\cite{weinberg2023sharing,karnan2022scand}.
These small wheeled platforms must negotiate uneven terrain, blocked routes, and interactions with people, which can interrupt navigation and require remote or physical assistance~\cite{boker2025navigating}.
Understanding these interactions requires visual reasoning about motion, terrain, and the robot's response to its surroundings.
Although critical events occur infrequently in our fleet recordings, they expose operational limits that are difficult to assess from routine driving alone.
Normal behavior dominates these recordings, leaving critical interactions buried within long sessions.
Making these experiences accessible is therefore important for studying sidewalk-robot reliability and evaluating whether models can anticipate difficult situations.

Existing navigation datasets provide complementary resources but differ in their access to physically grounded robot interactions.
Street-view and simulation benchmarks support navigation research without recording the physical responses of deployed robots~\cite{chen2019touchdown,krantz2020vlnce}.
Human-carried and web-video datasets capture diverse environments but do not directly measure robot-specific control inputs and execution outcomes~\cite{nguyen2023musohu,liu2025citywalker}.
Real-world robot datasets provide this embodied evidence, but those compared in Table~\ref{tab:related} contain fewer recorded hours~\cite{karnan2022scand,hirose2025learning,berkeleyfrodobots7k}.
We introduce \textbf{\dataset}, organizing 27,000 hours of real-world robot navigation with multimodal metadata, critical-event annotations, and cross-date multi-traverse correspondences\footnote{We thank FrodoBots AI and BitRobot for providing the raw dataset. The proposed dataset \dataset is available for non-commercial use only; for commercial use, please contact the authors.}.

We define critical navigation events through four observable categories: \textit{flip}, \textit{no response}, \textit{human intervention}, and \textit{back-out}.
Fine-grained annotations distinguish their interaction contexts, including routine and obstacle-responsive reversing.
We mine candidate events using operator commands and physical sensor responses, refine their categories using video, and have two researchers independently validate the annotations.
We further link repeated route segments across dates, connecting critical interactions with other observations of the same physical locations.

Anticipating critical events provides a practical test of whether visual models can identify precursors to these interactions.
We establish a critical-event prediction benchmark: given seven seconds of video, predict whether a target event begins within the next three seconds.
Validated event clips are paired with an equal number of randomly sampled non-event clips of the same duration.
The benchmark targets flips, no-response events, and back-outs; human-intervention clips are excluded.
We evaluate existing models under a shared temporal prediction protocol, with analyses grouped by event category.

Our main contributions are:
\begin{itemize}
    \item \textbf{A structured 27K-hour fleet corpus} with indexed multimodal recordings, sensor-availability and coverage information, and environmental and geographic metadata.
    \item \textbf{Human-validated critical-event annotations} spanning four categories, based on commands, telemetry and independent video review by two researchers.
    \item \textbf{Cross-date multi-traverse annotations} linking repeated route segments for comparisons of critical interactions at the same locations under changing conditions.
    \item \textbf{A critical-event prediction benchmark} comparing five models on shared flip and non-flip clips to assess anticipation and warning timing.
\end{itemize}

\providecommand{\toprule}{\hline}\providecommand{\midrule}{\hline}\providecommand{\bottomrule}{\hline}
\ifdefined\rowcolor
  \def\relgroup#1{\rowcolor[gray]{0.92}\multicolumn{9}{c}{\textit{#1}} \\}
  \def\oursrow{\rowcolor[rgb]{0.84,0.88,0.95}}
\else
  \def\relgroup#1{\multicolumn{9}{c}{\textit{#1}} \\}
  \def\oursrow{}
\fi
\begin{table}[t]
\centering
\footnotesize
\setlength{\tabcolsep}{3.5pt}
\caption{\textbf{Comparison of navigation datasets.}
\textbf{Coll.} (collection source): A = autonomous, T = teleoperated, C = crowd teleoperated,
H = human-carried, W = web video, V = Street View, S = simulation.
\textbf{Env.} (environment): I = indoor, O = outdoor.
\textbf{\#\ Traj.}: trajectories, sessions or episodes, in each dataset's own unit.
\textbf{Sensor type}: R = RGB, S = stereo, D = depth, P = 360$^\circ$/fisheye, L = LiDAR, I = IMU,
G = GPS, O = wheel/visual odometry, A = audio; 2R = front and rear RGB.
--- indicates that data are not reported or are not applicable.}
\label{tab:related}
\resizebox{\columnwidth}{!}{%
\begin{tabular}{@{}l c c c c c c c c@{}}
\toprule
\textbf{Dataset} & \textbf{Platform} & \textbf{Coll.} & \textbf{Hour} & \textbf{\#\ Traj.} & \textbf{Metro area} & \textbf{Country} & \textbf{Env.} & \textbf{Sensor type} \\
\midrule
\relgroup{Street-view and simulation benchmarks}
Touchdown~\cite{chen2019touchdown}   & Panoramas      & V & ---    & 9.3K  & 1     & 1     & O   & P \\
VLN-CE~\cite{anderson2018r2r,krantz2020vlnce} & Sim agent & S & --- & 7.2K & --- & --- & I & R D \\
HM3D-OVON~\cite{yokoyama2024ovon}    & Sim agent      & S & ---    & 7.3M  & ---   & ---   & I   & R D \\
GOAT-Bench~\cite{khanna2024goat}     & Sim agent      & S & ---    & 725K  & ---   & ---   & I   & R D \\
InternData-N1~\cite{internvla2025}   & Sim agent      & S & 1,344  & 240K+ & ---   & ---   & I   & R D \\
\relgroup{Human and web-video datasets}
MuSoHu~\cite{nguyen2023musohu}       & Human          & H & 20     & 300   & 1     & 1     & I+O & S D P L I A \\
EgoWalk~\cite{akhtyamov2025egowalk}  & Human          & H & 50     & ---   & 1     & 1     & I+O & S D I \\
CityWalker~\cite{liu2025citywalker}  & Human          & W & 2,000+ & ---   & ---   & ---   & O   & R \\
\relgroup{Real-world robot datasets}
RECON~\cite{shah2021recon}           & Jackal         & A & 40     & 5K+   & 1     & 1     & O   & R S L I G O \\
SCAND~\cite{karnan2022scand}         & Spot, Jackal   & T & 8.7    & 138   & 1     & 1     & I+O & R D S L I O \\
SACSoN~\cite{hirose2024sacson}       & Wheeled        & A & 75     & ---   & ---   & ---   & I   & P L O \\
GND~\cite{liang2025gnd}              & Jackal         & T & 11.1   & ---   & 1     & 1     & O   & R P L I G O \\
LynxScenes~\cite{tian2026lynxscenes} & Wheel-legged   & T & 834    & 100K  & ---   & ---   & O   & P L I O \\
FrodoBots-2K~\cite{frodobots2k}      & Earth Rover    & C & 2K  & 9K+   & 10+   & ---   & O   & 2R I G O A \\
FrodoBots-7K~\cite{berkeleyfrodobots7k} & Earth Rover & C & 7K  & 186K  & ---   & ---   & O   & 2R I G O \\
\midrule
\oursrow \textbf{\dataset} & Earth Rover & C & \textbf{27K} & \textbf{160K} & \textbf{294}$^\ast$ & \textbf{56} & I+O & 2R I G O A \\
\bottomrule
\end{tabular}%
}

\vspace{2pt}
\parbox{\linewidth}{\scriptsize $^\ast$Nearest GeoNames places to session GPS, merged within 25\,km.}
\end{table}

%% file: sec/2_relatedwork.tex
\section{Related Work}
\label{sec:relatedwork}

\begin{figure*}[t]
\centering
\includegraphics[width=\linewidth]{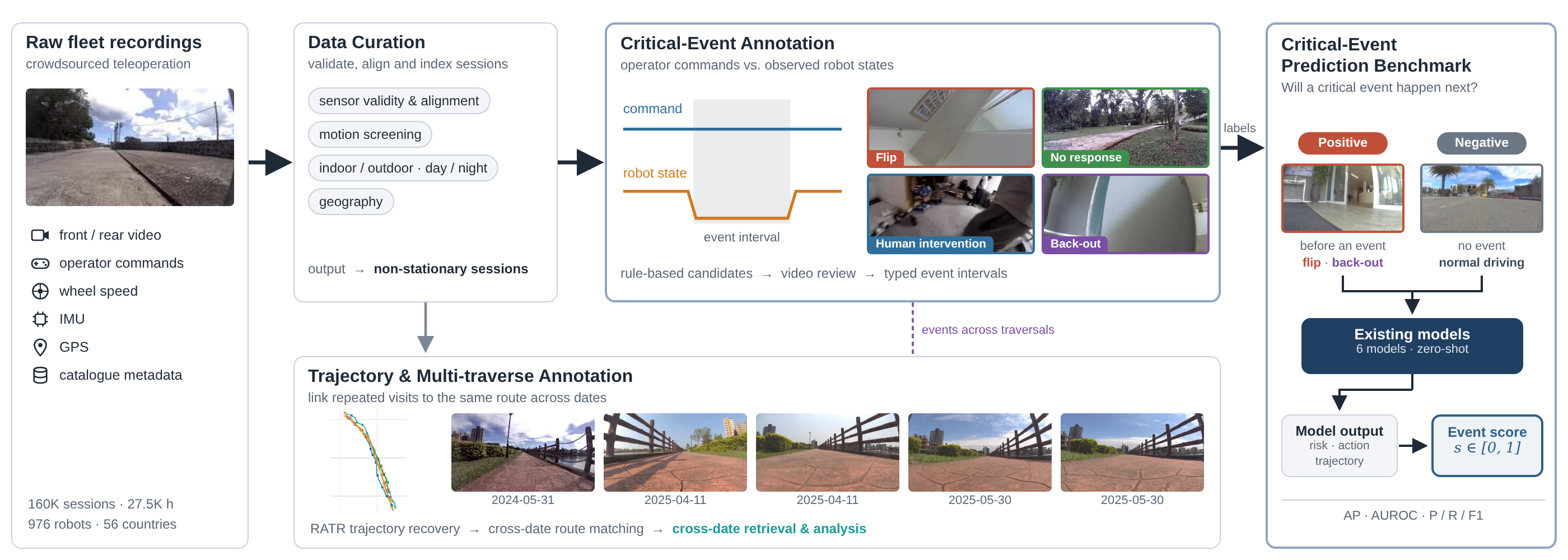}
\caption{The \dataset pipeline validates and aligns fleet video and telemetry, indexing sensor, environmental, and geographic metadata.
Motion screening and telemetry rules propose four event types for video review; trajectory recovery and route matching link cross-date traversals for retrieval and analysis.
The benchmark maps model outputs on event and non-event clips to common event scores.
}
\label{fig:pipeline}
\end{figure*}

Datasets and benchmarks for sidewalk navigation provide complementary coverage of visual context, social behavior, and embodied interaction (\cref{tab:related}).
Human-recorded and web-video collections~\cite{nguyen2023musohu,liu2025citywalker} capture diverse scenes and pedestrian interactions, but do not directly measure a robot's commanded and executed motion.
Robot-collected social-navigation datasets~\cite{karnan2022scand,hirose2024sacson} provide embodiment-specific observations and behavior, while crowdsourced fleet collections~\cite{frodobots2k,berkeleyfrodobots7k} extend the scale and diversity of teleoperated experience.
These resources support navigation learning; evaluating rare critical events additionally requires explicit temporal labels grounded in the robot's physical response.
Automotive event and repeated-route datasets~\cite{yao2020whenwherewhat,maddern2017robotcar} provide useful precedents for temporal annotation and long-term spatial context, although their vehicle-centered settings differ from sidewalk-robot operation.
Our work complements these directions by jointly indexing critical events and cross-date route correspondences within a structured fleet corpus and introducing a prediction benchmark grounded in these annotations.

Recent methods relevant to critical-event prediction span general video modeling, accident anticipation, and embodied navigation or world-action modeling.
General video models such as UniVid~\cite{luo2025univid} model scene appearance and motion over time, but their native objectives do not directly define a score for an upcoming critical event.
Accident-anticipation approaches, including TimeSouth and BADAS-Open~\cite{li2026videomae_taa, goldshmidt2025badas}, learn explicit risk estimates from driving video; their road-vehicle risk formulation differs from the tip-overs, command--response discrepancies, and reversing maneuvers of sidewalk robots.
Navigation and world-action models, including LightNav-0, OmniVLA, and FlowPilot~\cite{wang2026lightnav,hirose2025omnivla,he2026flowpilot}, connect perception with goal-conditioned actions or trajectories and provide complementary representations of spatial intent and motion. Another recent paradigm is self-supervised video models such as V-JEPA~2~\cite{assran2025vjepa2}, which learn predictive representations from unlabeled video.
Applying these models to critical-event prediction requires aligning their input assumptions and translating their native outputs into a common future-event score.
Our benchmark compares these model families on fifteen-second clips, restricting each score to video observed up to that time and using shared event definitions.

%% file: sec/3_dataset.tex
\section{\dataset Dataset}
\label{sec:dataset}

The \dataset pipeline (\cref{fig:pipeline}) aligns video and telemetry, indexes sensor availability and environmental and geographic metadata, and annotates critical interactions and repeated traversals across dates.

\subsection{Fleet Recordings and Data Curation}

Our corpus contains approximately 160,000 teleoperated sessions across 56 countries and territories, spanning indoor and outdoor environments.
Recordings include front- and rear-camera video, operator commands, four-wheel speeds, inertial measurements, and GPS, with sensor availability varying across sessions.

We validate sensor measurements and align video with telemetry using recorded timestamps and video-segment timing.
The session database explicitly documents missing and invalid data, including non-numeric values and \texttt{N/A} entries, together with per-sensor temporal coverage.
We further distinguish navigation activity from inactive recordings, using operator commands as the primary evidence and other motion sensors as supporting evidence when command coverage is sparse.
Only sessions with evidence of motion enter critical-event mining and trajectory analysis; sessions with insufficient evidence retain unknown status.

We use a frozen Perception Encoder (PE)~\cite{bolya2025perception} to classify sampled opening camera observations as indoor or outdoor and, for outdoor sessions, daytime or nighttime.
These labels characterize the sampled opening interval.
We associate GPS observations with OpenStreetMap (OSM)\footnote{\url{https://www.openstreetmap.org/}} geographic data to derive location metadata, retaining unknown labels when geographic evidence is insufficient.

\subsection{Critical-Event Annotation}

We define \textbf{critical navigation events} through four observable categories: \textit{flip}, \textit{no response}, \textit{human intervention}, and \textit{back-out}.
These categories organize changes in robot attitude, command--response discrepancies, external handling, and reversing maneuvers.
Fine-grained labels describe the interaction context, including deliberate reversing and immobilizing terrain such as grass, when supported by the observations.
The category identifies the observed event, while its subclass distinguishes the circumstances in which it occurs.
Consequently, a critical-event annotation does not automatically imply a collision, unsafe behavior, or navigation failure.
\cref{tab:mismatch} defines each category through its operator commands and observed robot states.


\begin{table}[t]
\centering
\caption{Critical-event definitions and evidence.}
\label{tab:mismatch}
\begingroup
\small
\setlength{\tabcolsep}{4pt}
\renewcommand{\arraystretch}{1.1}
\begin{tabular}{@{}
p{\dimexpr0.43\columnwidth-\tabcolsep\relax}
p{\dimexpr0.57\columnwidth-\tabcolsep\relax}
@{}}
\toprule
\multicolumn{2}{@{}p{\columnwidth}@{}}{
\raggedright\textbf{Flip.}
The robot tips over during navigation and remains in a non-upright posture.
}\tabularnewline[2pt]
\raggedright\textit{Command:} Drive input\newline
just before onset.
&
\raggedright\textit{Robot state:} Rapid tilt,\newline
then a stable tipped posture.
\tabularnewline
\midrule

\multicolumn{2}{@{}p{\columnwidth}@{}}{
\raggedright\textbf{No response.}
Repeated forward or reverse commands produce negligible wheel rotation over a sustained interval.
}\tabularnewline[2pt]
\raggedright\textit{Command:} Repeated\newline
forward/reverse inputs.
&
\raggedright\textit{Robot state:} Wheel speeds\newline
remain near zero.
\tabularnewline
\midrule

\multicolumn{2}{@{}p{\columnwidth}@{}}{
\raggedright\textbf{Human intervention.}
A person physically handles or repositions the robot during a command-free interval within a navigation session.
}\tabularnewline[2pt]
\raggedright\textit{Command:} No drive input.
&
\raggedright\textit{Robot state:} Attitude changes\newline
or elevated vibration.
\tabularnewline
\midrule

\multicolumn{2}{@{}p{\columnwidth}@{}}{
\raggedright\textbf{Back-out.}
The robot reverses after forward travel and a pause; subclasses distinguish routine reversing, obstacle responses, and other contexts.
}\tabularnewline[2pt]
\raggedright\textit{Command:} Forward,\newline
stop, then reverse.
&
\raggedright\textit{Robot state:} Forward motion,\newline
pause, then backward motion.
\tabularnewline
\bottomrule
\end{tabular}
\endgroup
\end{table}

We use telemetry to locate candidate intervals efficiently within long recordings.
Operator commands indicate intended motion, wheel speeds measure the actuation response, and acceleration measurements reveal attitude changes and vibration.
The pipeline checks sensor usability, screens normal periods, and applies category-specific temporal rules to find sustained discrepancies or characteristic motion sequences.
Critical-event categories and temporal intervals are automatically assigned using category-specific rules applied to synchronized onboard signals.
For example, a forward--stop--reverse sequence identifies a back-out event.
Two researchers independently conduct a brief visual check of the automatically labeled clips to confirm the event labels.
The aligned timestamps enable direct retrieval of the corresponding video clips, with examples shown in Figure~\ref{fig:critical_event_examples}.
Detailed detection rules and sensor-validity checks are provided in the supplementary material.



\begin{figure}[t]
\centering
\includegraphics[width=0.9\linewidth]{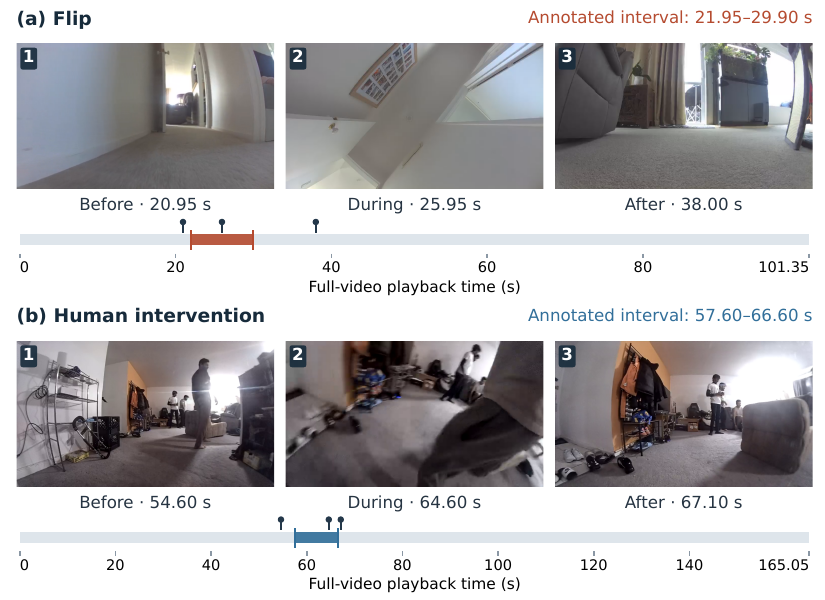}\\[2pt]
\includegraphics[width=0.9\linewidth]{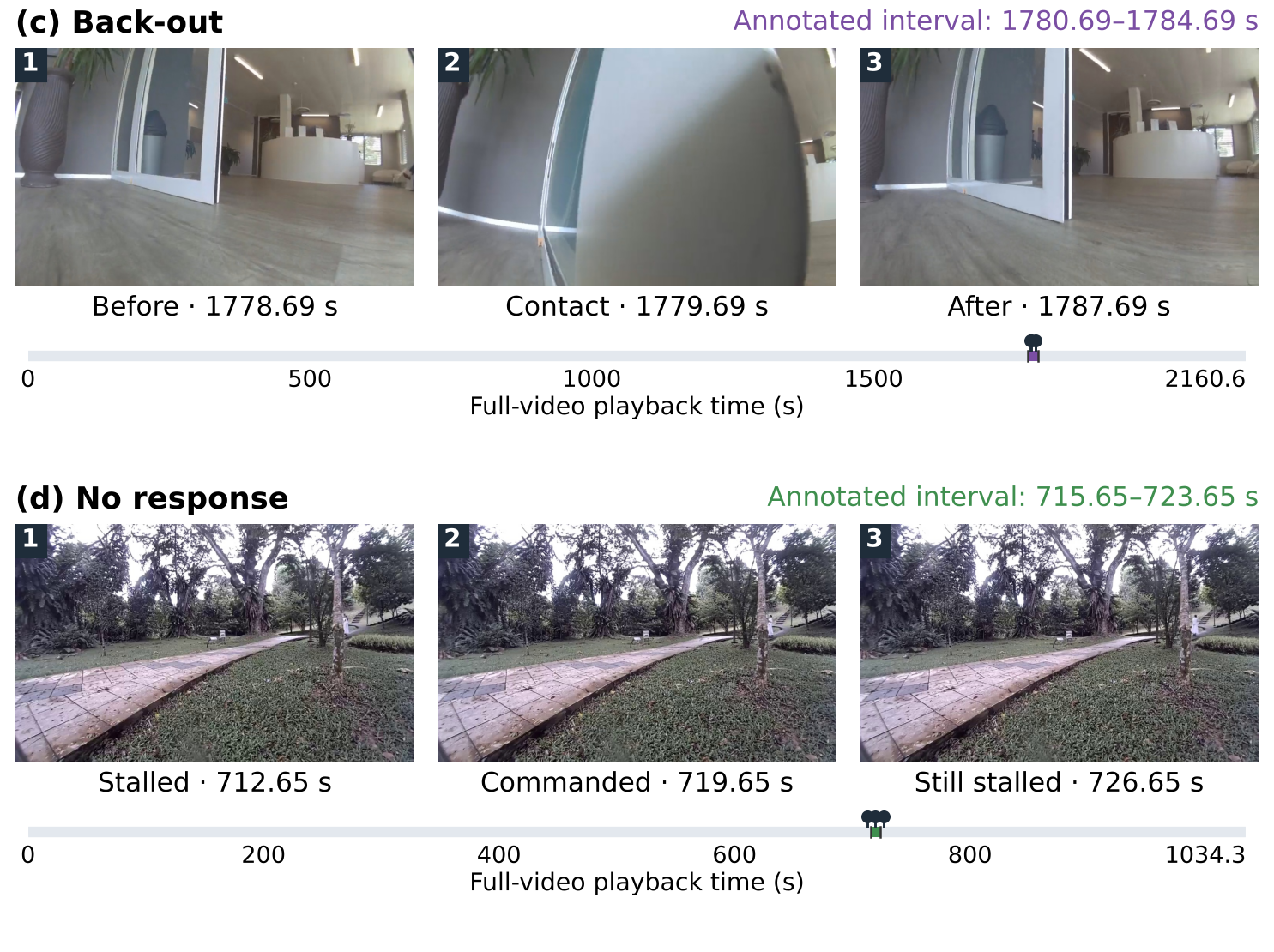}
\caption{Example flip (a), human-intervention (b), back-out (c), and no-response (d) detections in non-stationary sessions. The displayed front-camera frames are selected to illustrate the scene context and robot behavior, and may fall inside or outside the annotated event interval. The shaded timeline denotes the detector annotation, and frame markers locate the displayed observations on the full playback axis. 
}
\label{fig:critical_event_examples}
\end{figure}

\begin{figure*}[t]
\centering
\includegraphics[width=0.85\linewidth]
{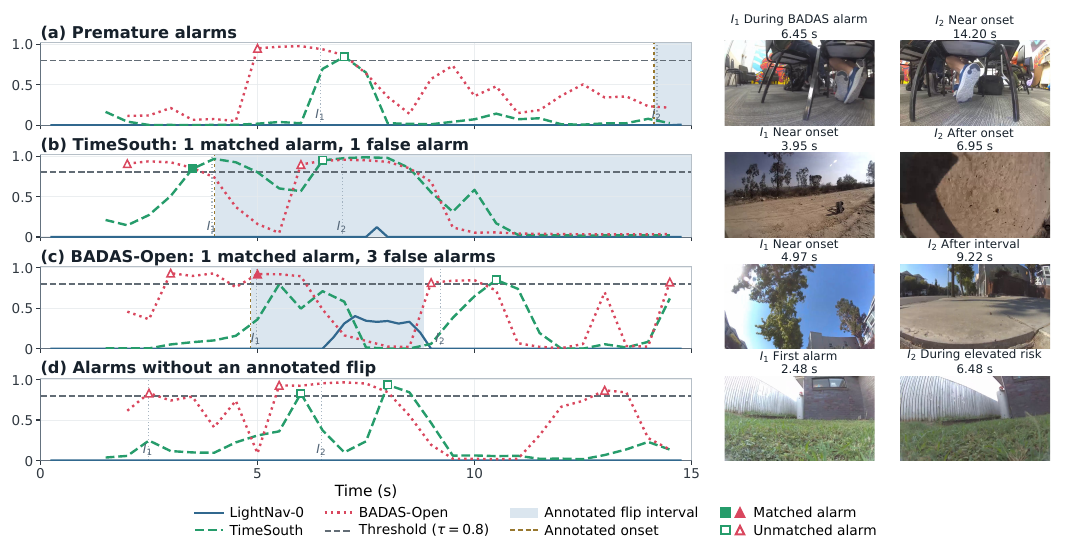}
\caption{Score trajectories from LightNav-0~\cite{wang2026lightnav}, TimeSouth~\cite{li2026videomae_taa}, and BADAS-Open~\cite{goldshmidt2025badas} on four 15-second clips; shading marks annotated flips.
The original threshold (0.8) and alarm annotations illustrate score behavior only; quantitative results use the common threshold of 0.8 and the $[-2,+1]$\,s matching window.}
\label{fig:critical_event_qualitative}
\end{figure*}

\subsection{Trajectory and Multi-Traverse Annotation}
We reconstruct geographically referenced trajectories to identify recordings that revisit the same physical corridors.
Raw GPS can contain stale positions, missing observations, and inconsistencies with wheel or heading measurements.
Reliability-Aware Trajectory Recovery (RATR) addresses these issues by jointly estimating robot poses, wheel-scale corrections, and compass biases over short temporal windows.
Robust optimization combines fresh GPS anchors with wheel-derived motion and validated heading measurements. Repeated GPS coordinates contribute a single representative observation, avoiding redundant position constraints when other sensors indicate motion.
Unsupported intervals fall back to short-gap interpolation or remain unreconstructed, and reliability labels indicate the available geographic and motion evidence. We evaluate RATR against MBRA's trajectory filtering method~\citep{hirose2025learning}, using synthetic reference trajectories under controlled sensor corruptions (Sec.~\ref{sec:trajectory_multitraverse_results}).

We retrieve repeated traversals by requiring continuous route correspondence across recording dates.
After geographic shortlisting, the matcher searches for ordered overlap in either travel direction, reducing matches caused by isolated proximity or brief intersection crossings.
Each correspondence records paired temporal intervals and spatial agreement measurements, enabling observations to be retrieved from both recordings.
Matched pairs form connected components representing networks of overlapping route segments, rather than necessarily a single route shared end-to-end by every recording.

We assess candidate correspondences using OSM geographic context and a visually reviewed subset.
Full-corpus processing identifies geometrically qualifying correspondences involving approximately 61,000 sessions across 340 connected components.
These links connect observations across dates and scene conditions, including other visits to locations containing critical events.

%% file: sec/4_benchmark.tex
\section{Critical-Event Prediction Benchmark}
\label{sec:benchmark}

\subsection{Task Definition}
\label{sec:prediction_task}


Anticipating critical navigation events can provide time for intervention before a difficult interaction unfolds.
The relevant visual cues must therefore be recognized before the event becomes directly observable.
We formulate \textbf{critical-event prediction} as scoring a video clip over time: at each moment, the model judges from the video observed so far whether a target event is occurring or about to occur.
For a fifteen-second clip $V$, the model receives at time $t$ only the observed prefix $V_{\mathrm{obs}}=V[0,t]$ and produces a score $s(t)$:
\begin{equation}
    s(t)=f(V_{\mathrm{obs}}), \qquad
    \hat{y}(t)=\mathbf{1}[s(t)>\tau],
\end{equation}
Here, $f$ denotes the model together with its task-specific output mapping, and $\tau$ converts the score into a binary prediction.
Larger scores indicate stronger model support for a target event.
Models that score a whole clip at once are evaluated at the end of the clip, with $V_{\mathrm{obs}}=V[0,15]$.
A clip is positive when it contains an annotated event onset $t_e$, and negative for a non-event clip.
We evaluate two settings.
In \emph{detection}, alarms are extracted from the score timeline, which can include the event itself.
In \emph{anticipation}, ranking uses only pre-onset observations; score pooling and negative-reference times are specified below.
Future frames and event labels are unavailable to the model at inference.

The primary benchmark evaluates \textit{flip} and \textit{back-out} events using the definition in \cref{tab:mismatch}.
\textit{No response} and \textit{human intervention} clips are excluded: no-response intervals can reflect terrain-related mobility constraints, sensor errors, or communication failures that are difficult to distinguish from video alone, while human intervention may lack clear visual precursors to the decision to intervene.
Fine-grained contextual labels are retained for analysis, including the distinction between routine and obstacle-responsive reversing.
The prediction target is the occurrence of an annotated event; it does not assume that every event represents a collision or an unsafe action.

\begin{table*}[t]
\centering
\begin{minipage}[t]{0.56\textwidth}
\vspace{0pt}
\caption{\textbf{Online flip evaluation on \dataset.} All five methods use the same 2,999 clips. Precision, recall, and F1 are averaged per session.}
\label{tab:prediction_benchmark}
\centering
\footnotesize
\setlength{\tabcolsep}{2pt}
\begin{tabular*}{\linewidth}{@{\extracolsep{\fill}}lrrrrr@{}}
\toprule
\textbf{Method} & \textbf{Precision (P)} $\uparrow$ & \textbf{Recall (R)} $\uparrow$ & \textbf{F1} $\uparrow$ & \textbf{mAP} $\uparrow$ & \textbf{mAUC} $\uparrow$ \\
\midrule
Random (baseline) & 0.073 & 0.099 & 0.054 & 0.442 & 0.500 \\
UniVid & 0.088 & 0.338 & 0.109 & 0.499 & 0.586 \\
TimeSouth & 0.100 & 0.154 & 0.093 & 0.611 & 0.689 \\
BADAS-Open & \textbf{0.216} & 0.473 & \textbf{0.228} & \textbf{0.673} & \textbf{0.748} \\
OmniVLA & 0.129 & 0.318 & 0.135 & 0.577 & 0.663 \\
FlowPilot & 0.079 & \textbf{0.548} & 0.111 & 0.472 & 0.565 \\
\bottomrule
\end{tabular*}

\vspace{2pt}
\raggedright
$P=TP/(TP+FP)$, $R=TP/(TP+FN)$, $F1=2TP/(2TP+FP+FN)$.\\
mAP: mean AP; mAUC: mean ROC AUC over $h=0.5,1,1.5$\,s.
\end{minipage}\hfill
\begin{minipage}[t]{0.42\textwidth}
\vspace{0pt}
\caption{\textbf{Within-group flip discrimination.} Five models on 77 groups; higher is better.}
\label{tab:multitraverse_pair_success}
\centering
\footnotesize
\setlength{\tabcolsep}{2pt}
\begin{tabular*}{\linewidth}{@{\extracolsep{\fill}}lr@{}}
\toprule
\textbf{Method} & \textbf{WPSR} $\uparrow$ \\
\midrule
Random (baseline) & 0.050 \\
UniVid & 0.215 \\
TimeSouth & 0.139 \\
BADAS-Open & \textbf{0.285} \\
OmniVLA & 0.140 \\
FlowPilot & 0.261 \\
\bottomrule
\end{tabular*}

\vspace{2pt}
\raggedright
$\mathrm{WPSR}=\mathrm{mean}_g[(H_g/P_g)(Q_g/N_g)]$: pair success.\\
$H/P$: flip TP$\ge1$ fraction; $Q/N$: non-flip FP$=0$ fraction.
\end{minipage}
\end{table*}

\subsection{Benchmark Construction and Evaluation}
\label{sec:benchmark_evaluation}

Critical events are infrequent in the full corpus, so controlled comparison requires an explicitly constructed evaluation set.
Positive clips are extracted from validated target-event annotations as fifteen-second clips that contain the event onset; flip onsets fall anywhere from 2 to 15 seconds into the clip, and back-out onsets at 7.5 seconds.
Negative clips of the same duration are sampled from recording intervals without annotated critical events.
The shared five-model flip evaluation set contains 2,999 clips (1,322 positive and 1,677 negative) from 2,300 sessions of 444 robots, with complete score coverage at all evaluated lead times.
The back-out split contains 116 positive and 116 negative clips from 138 robots.
Nearly all annotated flips (1,930 of 1,966) occur on these robots, so models trained on \dataset{} have no held-out robots to test on.
Models trained on \dataset{} are cross-fitted: robots are divided into five folds, and each clip is scored by a model that never saw its robot.
Because different robots revisit the same places, robot-disjoint partitions are not place-disjoint; \cref{sec:event_multitraverse_analysis} uses repeated traversals to test this directly.

The common 15-second clip makes the temporal prediction problem consistent between models with different input formats.
Model-specific frame sampling, preprocessing, and derived inputs are restricted to the frames observed up to each score time.
The conversion of the native output of each model to a score is described in \cref{sec:prediction_results}.
For the reported online metrics, alarms use the fixed threshold $\tau=0.8$ on the supplied model scores.
UniVid's supplied raw cutoff of 0.437 is mapped monotonically to $\tau=0.93$; the other models' supplied scores are unchanged.
This mapping preserves rankings but does not establish probability calibration.

For five-model ranking, positives use the maximum score in the 0.5-second window ending $h=0.5,1,1.5$\,s before the first onset; negatives use their final 0.5 seconds.
mAP and mAUC average AP and full ROC AUC over these lead times.
The separate probe analysis compares $s(t_e-\Delta)$ with non-event scores at the same clip time.
Each contiguous run with $s(t)>0.8$ creates one alarm at its first sample.
Alarms match annotated onsets one-to-one within $[-2,+1]$\,s relative to the ground-truth onset.
Matching maximizes the number of valid pairs within each clip; unmatched alarms count as false positives and unmatched onsets as false negatives.
Counts are summed across each session's clips before computing metrics.
Precision, recall, and F1 are computed per session and averaged, excluding undefined values separately for each metric.
This onset-localization protocol permits up to one second of delay; pre-onset ranking separately measures anticipation.
These metrics characterize the constructed benchmark, not the full corpus's event frequency.


%% file: sec/5_experiments_new.tex
\section{Experiments}
\label{sec:experiments}

\begin{table*}[t]
\centering
\begin{minipage}[t]{0.49\textwidth}
\vspace{0pt}
\caption{\textbf{Positive-only back-out trends on \dataset.} All four models use the same 116 clips; the fraction counts clips with a negative within-event score slope.}
\label{tab:backout_trends}
\centering
\footnotesize
\setlength{\tabcolsep}{2pt}
\begin{tabular*}{\linewidth}{@{\extracolsep{\fill}}lrrr@{}}
\toprule
\textbf{Method} & \textbf{Positive clips} & \textbf{Decreasing} & \textbf{Fraction} \\
\midrule
Random (baseline) & 116 & 58 (expected) & 0.500 \\
TimeSouth & 116 & 84 & 0.724 \\
BADAS-Open & 116 & 88 & \textbf{0.759} \\
OmniVLA & 116 & 57 & 0.491 \\
FlowPilot & 116 & 36 & 0.310 \\
\bottomrule
\end{tabular*}

\vspace{2pt}
\raggedright
Positives: clips with back-out GT; slope $<0$: decreasing model score.\\
Fraction = decreasing / 116; Random: fair-coin expectation.
\end{minipage}\hfill
\begin{minipage}[t]{0.49\textwidth}
\vspace{0pt}
\caption{\textbf{Synthetic trajectory reconstruction.}
Position RMSE (m) against simulator trajectories over 40 trials per condition.}
\label{tab:mbra_comparison}
\centering
\footnotesize
\setlength{\tabcolsep}{2pt}
\begin{tabular*}{\linewidth}{@{\extracolsep{\fill}}lrrrr@{}}
\toprule
\textbf{Condition} & \textbf{MBRA} & \textbf{RATR}
& $\boldsymbol{\Delta}$ & \textbf{95\% CI} \\
\midrule
Nominal
& 0.585 & \textbf{0.205} & $-0.380$
& $[-0.417,-0.343]$ \\
GPS dropout
& 0.273 & \textbf{0.216} & $-0.057$
& $[-0.105,-0.012]$ \\
GPS outliers
& 0.887 & \textbf{0.319} & $-0.568$
& $[-0.755,-0.401]$ \\
Timestamp offset
& 0.700 & \textbf{0.411} & $-0.289$
& $[-0.327,-0.255]$ \\
Wheel-scale fault
& \textbf{0.585} & 0.661 & $+0.076$
& $[+0.010,+0.137]$ \\
\bottomrule
\end{tabular*}

\vspace{2pt}
\raggedright
$\Delta$: mean paired RMSE difference (RATR $-$ MBRA).\\
Confidence intervals are bootstrapped over trials.
\end{minipage}
\end{table*}

\begin{table}[t]
\centering
\small
\caption{\textbf{Anticipating flips.} AUROC of the score $\Delta$ seconds before the onset against non-event clips at corresponding times.}
\label{tab:anticipation}
\begin{tabular}{@{}lcccc@{}}
\toprule
\textbf{Model} & $\Delta=0$ & 0.5\,s & 1\,s & 2\,s \\
\midrule
UniVid (causal scan) & 0.599 & 0.580 & 0.574 & 0.569 \\
V-JEPA~2 probe & \textbf{0.778} & \textbf{0.749} & \textbf{0.732} & \textbf{0.706} \\
\bottomrule
\end{tabular}
\end{table}


\subsection{Critical-Event Prediction}
\label{sec:prediction_results}

We evaluate SOTA models introduced in \cref{sec:relatedwork}.
UniVid uses the released BAGEL-7B-MoT video-understanding pipeline; TimeSouth uses the released VideoMAE-v2 accident-anticipation model.
UniVid scores $P(``yes")$ for whether the robot flipped from 16 uniformly sampled frames per window; its online scan uses the preceding second every 0.25\,s.
LightNav-0's navigation intent and action outputs require conversion to an event score.

OmniVLA uses the released 7B checkpoint with a drive-forward instruction.
FlowPilot uses the released streaming checkpoint, a DUNE ViT-S/14 backbone, and a goal straight ahead, without position, velocity, or depth inputs.
Both are evaluated zero-shot every 0.5\,s: OmniVLA observes the current frame, and FlowPilot the preceding 0.25\,s.
Their adapters assign higher event scores to predicted slowdowns and turns.
Online scoring uses only observations available up to each score time.

\paragraph{Online flip evaluation.}
\Cref{tab:prediction_benchmark} compares five models on 2,999 fifteen-second clips (1,322 flip and 1,677 non-flip; 2,300 sessions).
Each contiguous run above 0.93 creates an alarm at its first sample, matched one-to-one to annotated onsets within $[-2,+1]$\,s.
Precision, recall, and F1 are session averages, excluding undefined values per metric.
For ranking, we take the maximum score in a 0.5-second window ending 0.5, 1.0, or 1.5 seconds before the first flip; negatives use their final 0.5 seconds.
mAP and mAUC average AP and full ROC AUC over these lead times.
The random baseline reports expectations under a 50\% chance of one uniformly timed alarm per clip for event metrics and independent continuous random scores for ranking metrics.

\Cref{fig:critical_event_qualitative} shows that scores can rise before an event or remain elevated without an annotated flip, motivating separate evaluation of ranking and alarm timing.

\paragraph{Is the pre-event signal learnable?}
The evaluated models are applied without training on \dataset{}, so their limitations could reflect a domain gap rather than an absence of visual precursors.
To separate the two, we train a lightweight probe on frozen V-JEPA~2 features~\cite{assran2025vjepa2}.
The probe encodes 16 frames covering the three seconds before each score time and scores the resulting spatio-temporal tokens with a small MLP.
It is trained to separate the three seconds before annotated flips from normal driving, cross-fitted by robot (\cref{sec:benchmark_evaluation}), and applied every 0.25 seconds (see supplementary material). 
\Cref{tab:anticipation} compares \textit{anticipation} on the same flips cross-fitted (\cref{sec:benchmark_evaluation}) on UniVid.
UniVid's causal scan scores the moments before a flip only slightly above normal driving at the same time (AUROC 0.60 at the onset and 0.57 one second earlier), whereas the probe reaches 0.78 and 0.73, and remains at 0.71 two seconds before the onset.
The pre-event video therefore may carry a \textit{learnable signal}. Ultimately, the probe alarms a median 1.5 seconds \textit{earlier} as it responds before the onset, against a median 0.7 seconds \textit{late} on UniVid.

\begin{figure*}[t]
\centering
\includegraphics[width=0.85\textwidth]{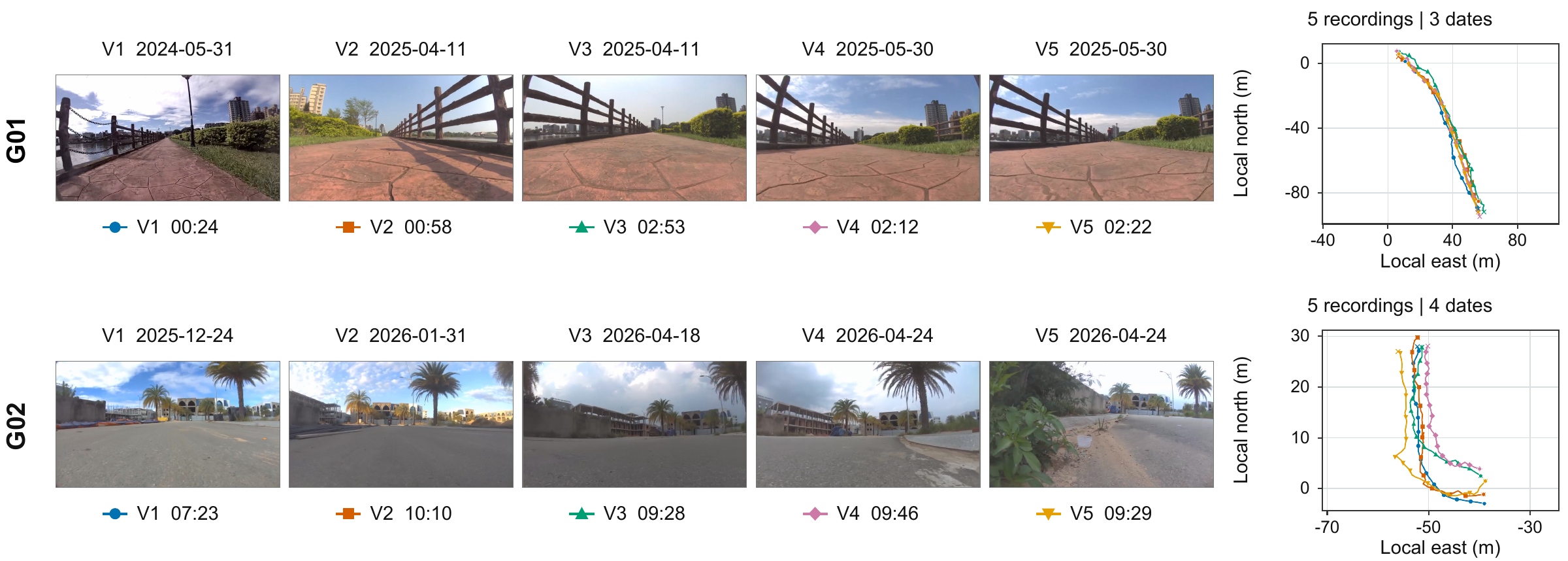}
\caption{Cross-date visual observations and trajectories from two verified repeated-route groups.
Each row pairs five front-camera views with their corresponding trajectories (right).
G01 shows persistent waterfront landmarks across visits, while G02 captures construction-related changes in a palm-lined forecourt.
Colors and markers identify the recordings; dates appear above the images.}
\label{fig:multitraverse_views}
\vspace{-10pt}
\end{figure*}

\begin{figure}[t]
\centering
\includegraphics[width=\linewidth]{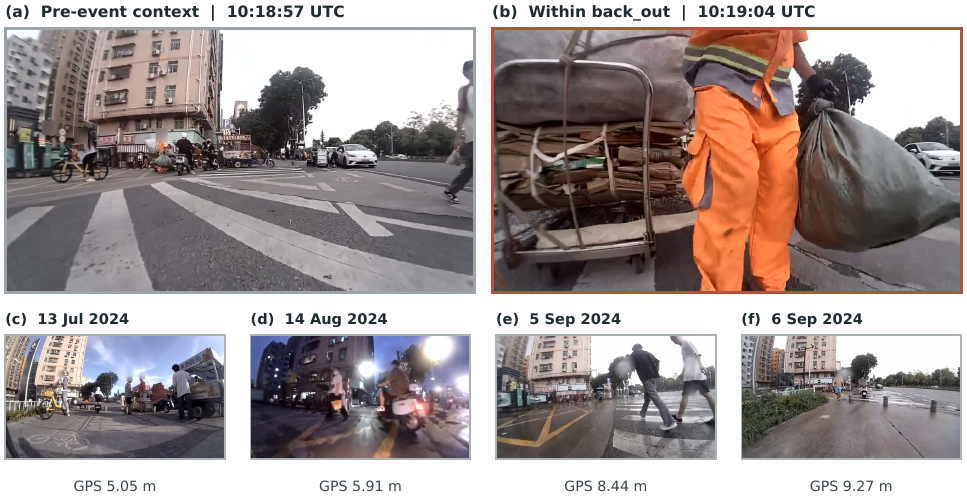}
\caption{Repeated traversals provide spatial context for a critical navigation event.
Panels (a--b) show observations before and during a human-validated back-out, near a worker and cart.
Panels (c--f) show matched views of the same crossing on four other dates under different weather, traffic, and lighting conditions.
GPS-based separations of 5.05--9.27\,m indicate approximate spatial proximity between the matched observations.}
\label{fig:multitraverse_anomaly}
\end{figure}

\begin{figure}[t]
\centering
\includegraphics[width=\linewidth]
{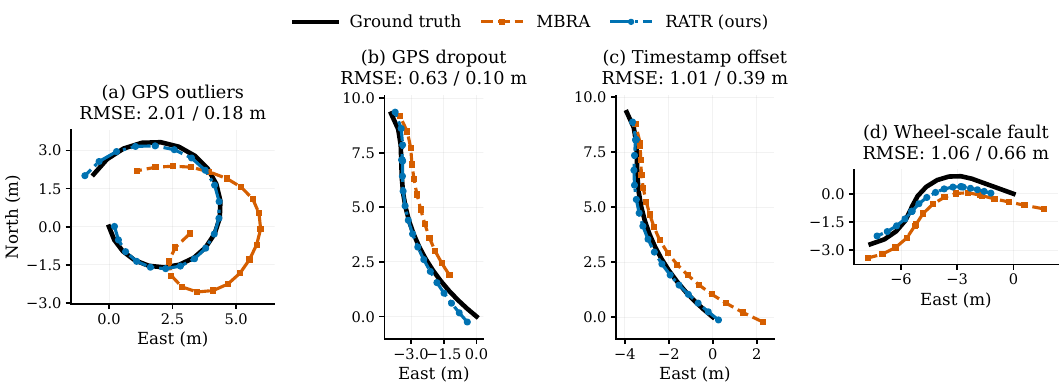}
\caption{Trajectory reconstruction (MBRA~\cite{hirose2025learning} vs. Ours).}
\label{fig:trajectory_final_1x4}
\vspace{-15pt}
\end{figure}

\paragraph{Collision-score trends during back-out.}
\Cref{tab:backout_trends} compares saved TimeSouth, BADAS-Open, OmniVLA, and FlowPilot scores on the same 116 positive clips from 113 sessions.
We fit an ordinary least-squares line to native 2\,Hz scores within the portion of each ground-truth back-out interval contained in the clip.
The \emph{decreasing-score fraction} is the equally weighted fraction of clips with a negative slope; constant or increasing scores do not contribute to this fraction.
Random independently predicts a decrease with probability 0.5.

\subsection{Trajectory Refinement and Multi-Traverse}
\label{sec:trajectory_multitraverse_results}

Since independently measured ground-truth trajectories are unavailable, we construct synthetic reference trajectories using a differential-drive model, consistent with the unicycle dynamics used by Hirose et al.~\citep{hirose2025learning}. 
Following MBRA~\cite{hirose2025learning}, we simulate GPS, wheel-speed, and heading measurements with controlled corruptions and evaluate both methods against the known reference poses.

We compare RATR against the original MBRA filtering implementation over 40 trials per condition, measuring position RMSE at common reconstruction timestamps before reliability gating. As shown in \cref{tab:mbra_comparison} and \cref{fig:trajectory_final_1x4}, RATR reduces RMSE by 21.1--65.0\% across four of five conditions, with paired 95\% confidence intervals excluding zero. Wheel-scale faults remain a limitation, under which MBRA achieves lower reconstruction error.

\cref{fig:multitraverse_views} illustrates retrieved traversals.
We evaluate visually reviewed same-route and different-route pairs using precision, recall, and F1, varying the minimum shared-route length; full-corpus counts measure coverage.
Details are in the supplementary material.

\subsection{Critical Events Across Repeated Traversals}
\label{sec:event_multitraverse_analysis}

We intersect event intervals with matched route segments to retrieve paired observations across dates, comparing critical interactions with other visits to the same location (\cref{fig:multitraverse_anomaly}).

Repeated traversals also provide a place-controlled test of prediction.
A model could score flip clips highly by recognizing places where flips occur as opposed to the precursors of the flip itself, and robot-disjoint partitions do not rule this out.
For each flip clip, we therefore select up to three clips from other dates in which a robot passes the flip location in the same direction without an annotated event, within 10 meters and 30 degrees of heading, and align them so that every clip reaches the location at the same time (1,400 clips in total; verified by video review).
A model that responds to the event should rank each flip clip above its own same-location clips about as often as above random non-event clips, and should rank the same-location clips like random ones.
The V-JEPA~2 probe described in \cref{sec:prediction_results} satisfies both criteria: it ranks flip clips above their same-location clips in 0.89 of pairs and above random non-event clips in 0.90, and ranks same-location clips against random ones at 0.48, close to chance.
These comparisons suggest that the probe's scores are not explained by place identity alone.

\paragraph{Distinguishing flips within linked session groups.}
Groups are connected components of the full SQLite multi-traverse session graph, including links through sessions without predictions.
Membership follows session connectivity, not clip-time overlap, so clips need not show the same location.
Components with at least two sessions and both labels yield 77 groups and 1,496 clips (836 flip, 660 non-flip), shared by all five models.
For group $g$, let $P_g,N_g$ count positive and negative clips, $H_g$ count positives with TP$\ge1$, and $Q_g$ negatives with FP$=0$.
The equal-group mean of successful positive--negative pair fractions is
\begin{equation}
\mathrm{WPSR}=\frac{1}{|\mathcal{G}|}\sum_{g\in\mathcal{G}}
\frac{H_g}{P_g}\frac{Q_g}{N_g}.
\label{eq:within_group_pair_success}
\end{equation}
\Cref{tab:multitraverse_pair_success} uses the online comparison's 0.93 threshold, $[-2,+1]$-second tolerance, and random-alarm baseline.

%% file: sec/6_conclusion.tex
\section{Conclusion}
\label{sec:conclusion}
\dataset provides a structured multimodal corpus of over 27,000 hours of robot navigation with human-validated critical-event annotations and cross-date multi-traverse correspondences.
The event annotations make rare critical interactions retrievable within routine fleet recordings, while multi-traverse links connect them with other visits to the same locations under changing weather, traffic, and lighting conditions.
This organization supports systematic comparisons of event and non-event observations within a shared spatial context.
The accompanying benchmark evaluates flip anticipation and alarm timing, complemented by analyses of model-score changes during back-out maneuvers.

The comparison reveals frequent false alarms and missed events, highlighting limitations in translating risk scores into reliable warnings.
A lightweight probe on frozen video features demonstrates that useful pre-event cues can be learned for flip anticipation.
Same-location comparisons further suggest that this predictive signal is not explained by place identity alone.
These findings identify gap between the visual precursors available in real-world scenes and the ability of existing models to use them for reliable, timely warnings.

\textbf{Limitations.}
The corpus reflects a single teleoperated platform, and evaluation uses recorded videos and synthetic trajectory references.
Transfer to other embodiments and autonomous deployments requires further evaluation.

%% file: sec/X_suppl_2.tex
\clearpage
\setcounter{page}{1}
\maketitlesupplementary
\appendix

\makeatletter
\DeclareRobustCommand{\citeS}[1]{\begingroup\@fileswfalse\cite{S:#1}\endgroup}
\makeatother
\providecommand{\aman}[1]{{\color[rgb]{0.8,0.3,0.1}(Aman: #1)}}

\startcontents[supp]
\section*{Supplementary Contents}
\printcontents[supp]{}{1}{\setcounter{tocdepth}{2}}

\section*{Benchmark clarifications}
\noindent\textbf{Introduction.} The 7\,s input, 3\,s forecast, and equal class counts are reporting errors. The causal 15\,s flip benchmark uses 1,322 flips and 1,677 non-flips. No-response events are dataset annotations only (Sec.~\ref{app:protocol}).

\noindent\textbf{Section 2 (submitted Ref.~[25]).} The FlowPilot citation to Wang et al.'s UAV model is incorrect. The benchmark uses He et al.'s sidewalk-navigation model~\citeS{he2026flowpilot} (Sec.~\ref{app:omnivla}).

\noindent\textbf{Section 4.2 and Figure 4 caption.} The quantitative threshold of 0.8 is a typo. Reported alarms use 0.93. Figure~4 illustrates 0.8 (Sec.~\ref{app:protocol}).

\noindent\textbf{Section 5.1.} The 16-frame UniVid description is incorrect. UniVid uses up to three frames per score (Sec.~\ref{sec:suppl_univid}).

\noindent\textbf{Section 5.3.} ``Verified by video review'' refers to a sampled audit of 95 candidate controls from 40 flip groups (Sec.~\ref{sec:suppl_same_place}).

\section{Dataset Preprocessing Pipeline}
\label{app:dataset_pipeline}
This section details how recordings are indexed and characterized, how critical events are automatically detected and validated, and how trajectories are reconstructed and linked across repeated traversals.




\subsection{Dataset Overview}
\label{app:dataset_overview}
\begin{figure}[h]
    \centering
    \begin{minipage}[t]{0.3\linewidth}
    \centering
    \includegraphics[width=\linewidth]{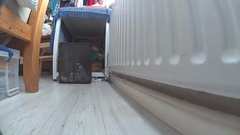}\par
    \vspace{2pt}{\small (a) Indoor}
    \end{minipage}\hfill
    \begin{minipage}[t]{0.3\linewidth}
    \centering
    \includegraphics[width=\linewidth]{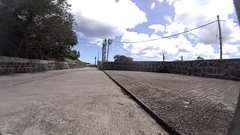}\par
    \vspace{2pt}{\small (b) Outdoor daytime}
    \end{minipage}\hfill
    \begin{minipage}[t]{0.3\linewidth}
    \centering
    \includegraphics[width=\linewidth]{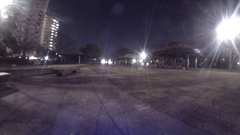}\par
    \vspace{2pt}{\small (c) Outdoor nighttime}
    \end{minipage}
    \caption{Representative front-camera views of the visual environment categories: indoor, outdoor daytime, and outdoor nighttime. A frozen Perception Encoder (PE)~\citeS{bolya2025perception} assigns indoor/outdoor labels and classifies outdoor observations as daytime or nighttime. Day/night is marked unknown for indoor sessions. Labels characterize only the sampled opening interval of each session.}
    \label{fig:environment_examples}
\end{figure}

We characterize recording sessions using the descriptors summarized in \cref{tab:session_keys}. To obtain visual environment labels, we apply a frozen Perception Encoder (PE)~\citeS{bolya2025perception} to front-camera frames sampled from the opening interval of each session. We first classify each session as indoor or outdoor, and then assign daytime or nighttime labels to outdoor sessions (marking indoor sessions as unknown). \Cref{fig:environment_examples} shows representative examples of these categories.

Because these environment labels are inferred solely from the opening interval, they may not capture mid-session transitions (e.g., moving between indoor and outdoor spaces). The remaining descriptors are derived from catalogue metadata or onboard sensor logs, with additional video verification for back-out annotations.

\begin{table}[t]
\centering
\small
\caption{Overview of the principal session descriptors and their sources. Environment labels are predicted from front-camera observations. Other descriptors are derived from catalogue records or sensor measurements; back-out annotations additionally undergo video confirmation.}
\label{tab:session_keys}
\begin{tabular}{@{}p{0.22\linewidth}p{0.72\linewidth}@{}}
\hline
\textbf{Key} & \textbf{Meaning} \\
\hline
Session duration & Catalogue recording duration, including stationary periods; duration groups are $[0,20)$, $[20,50)$, and $[50,\infty)$ minutes. \\[3pt]

Mission & Catalogue task type (\texttt{checkpoints}, \texttt{open}, or \texttt{pve}) and a free-text name; each type can have multiple names. \\[3pt]
Indoor / Outdoor & PE prediction from sampled front-camera observations. \\[3pt]
Day / Night & PE illumination label for outdoor sessions; unknown for indoor sessions. \\[3pt]
Sensor-based stationary & \texttt{Yes} (stationary), \texttt{No} (non-stationary), or \texttt{Unknown}\\
Critical Event & \texttt{Flip}, \texttt{Human Intervention}, \texttt{No Response}, and \texttt{Back-out Intervals}\\
Geography & Inferred from representative valid GPS coordinates.\\
Multi-traverse & Repeated-route matches identified by the other session's relative path, with paired UTC start / end intervals for the current and matched recordings. \\
\hline
\end{tabular}
\end{table}

\stepcounter{figure}

\subsection{Critical Event Detection Algorithms}
\label{app:critical-events}
\edef\savedintextsep{\the\intextsep}
\setlength{\intextsep}{4pt}

\begin{algorithm}[h]
\caption{IMU tagging}
\label{alg:imu}
\begin{algorithmic}[1]
\Require accelerometer samples $\mathbf{a}$
\Ensure sampling-rate group $k$, usability flag $\mathit{ok}$
\State $k \gets \textsc{RateGroup}(\mathbf{a})$ \Comment{50\,Hz / 62--67\,Hz / 100\,Hz}
\State $Q \gets \textsc{QuietSegments}(\mathbf{a})$ \Comment{stationary, stable direction, $\geq 5$\,s}
\State $\mathit{ok} \gets (k \neq 100\,\mathrm{Hz}) \wedge \neg\textsc{DeadAxis}(\mathbf{a}) \wedge \neg\textsc{Pinned}(\mathbf{a})$
\State $\mathit{ok} \gets \mathit{ok} \wedge (Q \neq \emptyset) \wedge \big|\,\overline{\|\mathbf{a}\|}_{Q} - 1\,\mathrm{g}\,\big| \leq \sin 5^\circ$
\State \Return $k, \mathit{ok}$
\end{algorithmic}
\end{algorithm}

\begin{algorithm}[h]
\caption{State tagging}
\label{alg:state}
\begin{algorithmic}[1]
\Require per-second tilt $\theta_t$, vibration $v_t$, commands $u_t$, wheel speed $\rho_t$; flag $\mathit{ok}$
\Ensure per-second state $s_t \in \{\texttt{normal}, \texttt{not\_normal}\}$
\If{no command and no wheel motion throughout the session}
    \State $s_t \gets \texttt{normal}\ \ \forall t$; \Return
\EndIf
\State $\mathbf{r} \gets$ most frequent gravity direction while stationary \Comment{reference pose}
\If{$\neg\mathit{ok} \,\vee\, \angle(\mathbf{r}, \mathbf{r}_{\mathrm{drive}}) \geq 25^\circ$} \Comment{$\mathbf{r}_{\mathrm{drive}}$: median direction while driving}
    \State $s_t \gets \texttt{not\_normal}\ \ \forall t$; \Return
\EndIf
\For{each second $t$}
    \State $c_t \gets (\theta_t \geq 25^\circ) \vee (v_t > 4\bar{v}) \vee$ commanded but stalled $\vee$ wheels turning without command
    \Statex \hspace{\algorithmicindent}\hspace{\algorithmicindent}$\vee$ abrupt stop $\vee$ reversal after forward motion $\vee$ rapid direction alternation
    \Statex \hspace{\algorithmicindent}\hspace{\algorithmicindent}$\vee$ insufficient progress $\vee$ repeated multi-direction attempts
    \If{data complete at $t$ $\wedge$ no $c$ within $\pm 10$\,s ($\pm 30$\,s for entrapment / flip)}
        \State $s_t \gets \texttt{normal}$
    \Else
        \State $s_t \gets \texttt{not\_normal}$
    \EndIf
\EndFor
\end{algorithmic}
\end{algorithm}

\newcommand{\Cond}[2][]{\Statex\hspace*{\dimexpr\algorithmicindent*2\relax}\parbox[t]{\dimexpr\linewidth-\algorithmicindent*2\relax}{\raggedright\hangindent=0.8em\hangafter=1 $\bullet$~#2\if\relax\detokenize{#1}\relax\else\hfill$\triangleright$~#1\fi\strut}}

Algorithms~\ref{alg:imu} and~\ref{alg:state} prepare per-second signals, namely tilt $\theta_t$, vibration $v_t$, operator command $u_t$ (forward/reverse component $\ell_t$), and wheel speed $\rho_t$, and mark each second as \texttt{normal} or \texttt{not\_normal}. Algorithms~\ref{alg:flip}--\ref{alg:bo} detect the four event categories of Tab.~\ref{tab:mismatch}; each event is a time interval $[t_s, t_e]$. All four detectors skip parked-only sessions and sessions that never respond to commands (the IMU-based flip and human-intervention detectors also skip sessions with an unusable IMU or tilt reference), search only \texttt{not\_normal} time, and require the input signals to be present around each event. Each caption gives the default thresholds; short windows such as ``a few seconds'' or ``shortly before'', and the remaining parameters, are specified in the released code.

\begin{algorithm}[htb]
\caption{Flip detection. Defaults: $\theta_{\mathrm{tip}} = 70^\circ$, $\theta_{\mathrm{up}} = 25^\circ$, $T_{\mathrm{tip}} = 3$\,s.}
\label{alg:flip}
\begin{algorithmic}[1]
\Require $\theta_t$, $u_t$, $\rho_t$; human interventions $H$ (Alg.~\ref{alg:hi});\newline thresholds $\theta_{\mathrm{tip}}, \theta_{\mathrm{up}}, T_{\mathrm{tip}}$
\Ensure flip events $F$
\State $F \gets \emptyset$
\For{each interval $[t_s, t_e]$ with $\theta_t \geq \theta_{\mathrm{tip}}$ lasting at least $T_{\mathrm{tip}}$}
    \State $t_f \gets$ onset: end of last $\theta_t < \theta_{\mathrm{up}}$ before $t_s$
    \If{all hold}
        \Cond{driven just before $t_f$}
        \Cond{tipped within a few seconds after $t_f$}
        \Cond[not carried]{$\theta_t$ steady on $[t_s, t_e]$}
        \Cond{no event of $H$ near $t_f$}
        \State $F \gets F \cup \{[t_f, t_e]\}$
    \EndIf
\EndFor
\State \Return $F$
\end{algorithmic}
\end{algorithm}

\begin{algorithm}[htb]
\caption{Human-intervention detection. Defaults: $\Delta\theta_{\mathrm{min}} = 20^\circ$, $T_{\mathrm{max}} = 60$\,s.}
\label{alg:hi}
\begin{algorithmic}[1]
\Require $\theta_t$, $v_t$, $u_t$; thresholds $\Delta\theta_{\mathrm{min}}, T_{\mathrm{max}}$
\Ensure human-intervention events $H$
\State $H \gets \emptyset$
\State $P \gets \{\, t : u_t = \mathbf{0}$, tilt jump or vibration spike at $t \,\}$
\For{each merged segment $[t_s, t_e]$ of $P$ lasting at most $T_{\mathrm{max}}$}
    \If{all hold}
        \Cond{range of $\theta_t$ around $[t_s, t_e]$ $\geq \Delta\theta_{\mathrm{min}}$}
        \Cond[not placement]{within the command period}
        \State $H \gets H \cup \{[t_s, t_e]\}$
    \EndIf
\EndFor
\State \Return $H$
\end{algorithmic}
\end{algorithm}

\begin{algorithm}[htb]
\caption{No-response detection. Defaults: $c_k = 0.10$ / $0.15$ for the 50\,Hz / 62--67\,Hz groups, $N_{\mathrm{att}} = 2$, $T_{\mathrm{nr}} = 5$\,s, $r_{\mathrm{min}} = 1.5$\,s$^{-1}$, $m_{\mathrm{max}} = 300$\,px.}
\label{alg:nr}
\begin{algorithmic}[1]
\Require $\ell_t$, $\rho_t$, video;\newline thresholds $c_k, N_{\mathrm{att}}, T_{\mathrm{nr}}, r_{\mathrm{min}}, m_{\mathrm{max}}$
\Ensure no-response events $N$
\If{wheel-speed records per second $< r_{\mathrm{min}}$}
    \State \Return $\emptyset$ \Comment{log gaps mimic stalls}
\EndIf
\State $N \gets \emptyset$
\State $A \gets$ attempts: $|\ell_t| \geq c_k$ with wheels stopped
\For{each episode $[t_s, t_e]$ of $A$, split at wheel motion or long gaps}
    \If{all hold}
        \Cond{$\geq N_{\mathrm{att}}$ attempts and $t_e - t_s \geq T_{\mathrm{nr}}$}
        \Cond[no motion]{cumulative optical flow $< m_{\mathrm{max}}$}
        \State $N \gets N \cup \{[t_s, t_e]\}$
    \EndIf
\EndFor
\State \Return $N$
\end{algorithmic}
\end{algorithm}

\begin{algorithm}[htb]
\caption{Back-out detection. Defaults: stop of 1--15\,s, reversal of 2--15\,s.}
\label{alg:bo}
\begin{algorithmic}[1]
\Require $u_t$, $\rho_t$, video
\Ensure back-out events $B$
\State $B \gets \emptyset$
\For{each reverse command, with $t_s$: stop, $t_e$: end of reversal}
    \If{all hold}
        \Cond{forward $\rightarrow$ brief stop $\rightarrow$ reverse with wheels turning $\rightarrow$ turn or forward}
        \Cond{isolated, non-habitual reversing}
        \Cond[obstacle]{video: motion near the stopped robot, or an abrupt change at the stop}
        \State $B \gets B \cup \{[t_s, t_e]\}$
    \EndIf
\EndFor
\State \Return $B$
\end{algorithmic}
\end{algorithm}

\subsection{Multi-Traversal Algorithm}
\label{app:multi_traversal_algorithm}

Algorithm~\ref{alg:multitraverse} details the geometric
matching procedure. We restrict correspondence discovery
to Tier-A/B trajectory sections
(\cref{tab:trajectory_tiers}) and use geographic
shortlisting to reduce the number of candidate pairs. These criteria identify geometric correspondences rather than independently visually verified revisits.

\begin{algorithm}[h]
\caption{GPS-aligned multi-traverse detection}
\label{alg:multitraverse}
\begin{algorithmic}[1]
\Require Globally referenced trajectories $\mathcal{T}$ with reliability tiers and recording dates
\Ensure Route candidates $\mathcal{C}$, short-overlap leads $\mathcal{S}$, candidate clusters $\mathcal{G}$
\State $\mathcal{C},\mathcal{S},\mathcal{G}\gets\emptyset$
\State Retain globally referenced Tier-A/B sections; shortlist overlapping cross-date pairs
\For{each shortlisted pair $(T_i,T_j)$}
    \State Resample at 5\,m; find ordered matches within 10\,m in both directions, enforcing gaps $\leq10$\,s and speeds $\leq3$\,m/s
    \State Compute longest continuous overlap $L_{ij}$ and its median and 90th-percentile separations $(d_{50},d_{90})$
    \If{$L_{ij}\geq25$\,m, $d_{50}\leq10$\,m, and $d_{90}\leq15$\,m}
        \State Label pairwise match strong if $L_{ij}\geq50$\,m and $d_{50}\leq8$\,m; otherwise partial
        \State Add pair and metrics to $\mathcal{C}$
    \ElsIf{$0<L_{ij}<25$\,m}
        \State Add $(i,j,L_{ij})$ to $\mathcal{S}$
    \EndIf
    \State Record coverage and evidence tiers
\EndFor
\State $\mathcal{G}\gets\textsc{ConnectedComponents}(\mathcal{C})$
\State \Return $\mathcal{C},\mathcal{S},\mathcal{G}$
\end{algorithmic}
\end{algorithm}

\subsection{Human Validation of Critical Events}
\label{app:human_validation}

The telemetry rules generate candidate intervals, which are followed by human validation of selected critical-event clips. \textbf{Two researchers independently review these clips} to confirm that the annotated events occurred and that the assigned categories are supported by the observed robot behavior and available telemetry. This step checks that selected annotations correspond to real recorded interactions rather than sensor artifacts alone. The review verifies event occurrence in the selected clips; it does not measure the number of events missed outside the candidate set. As defined in the main paper, critical-event categories include both failures and recovery or reversing behaviors, so a confirmed annotation does not necessarily imply a collision or unsafe action.

\subsection{Processing Coverage and Analysis Subsets}
\label{app:processing_coverage}

The indexed corpus contains 160,123 sessions totaling 27,534.03 recording hours. Indexing, detector eligibility, automatic annotation, human review, and benchmark inclusion are distinct stages. The corpus duration therefore describes the available recordings, rather than the amount of footage independently reviewed for every annotation type.

Event mining first checks navigation activity and the availability of the signals required by each detector. Flip and human-intervention detection additionally require usable inertial measurements and a valid tilt reference. No-response and back-out detection use command and wheel-response evidence, with video checks as described in the detection algorithms. Sensor gaps and detector-specific exclusions mean that eligibility differs by event category. Human review applies to selected candidate clips rather than every indexed recording. \Cref{tab:pipeline_coverage_summary} summarizes these stages.

\begin{table*}[t]
\centering
\small
\caption{\textbf{Documented processing and evaluation coverage.} Counts refer to the stated stage and unit; rows are not additive. Recording hours are reported for the indexed corpus. The benchmark and probe counts describe selected analysis sets, not exhaustive annotation coverage.}
\label{tab:pipeline_coverage_summary}
\begin{tabular}{@{}p{0.34\linewidth}p{0.60\linewidth}@{}}
\toprule
\textbf{Stage or analysis} & \textbf{Coverage} \\
\midrule
Indexed corpus & 160,123 sessions; 27,534.03 hours \\[2pt]
Route-matching eligibility & 76,713 trajectories \\[2pt]
Route-matching output & 61,444 sessions; 340 components \\[2pt]
Route-pair visual validation & 300 pairs: 292 same-route and 8 different-route \\[2pt]
Back-out candidate review & 161 candidates reviewed; 134 retained; 116 used in the positive benchmark set \\[2pt]
Flip benchmark & 2,999 clips: 1,322 flip and 1,677 non-flip; 2,300 sessions and 444 robots \\[2pt]
Back-out benchmark & 116 positive and 116 negative clips \\[2pt]
Probe training positives & 1,565 three-second pre-flip windows \\[2pt]
Place-controlled analysis & 399 flip clips and 1,001 same-location controls \\
\bottomrule
\end{tabular}
\end{table*}


The flip counts refer to different stages and analysis roles. The final annotation set contains 1,966 flip events. The benchmark's flip split contains 1,586 fifteen-second flip clips and 1,677 normal clips; the shared five-model benchmark keeps the 1,322 flip clips whose onset lies at least 4\,s into the clip, so that every model has scores at all evaluated lead times. Probe training uses 1,565 three-second pre-onset windows (\cref{sec:suppl_probe}) and robot-disjoint cross-fitting; each benchmark clip is scored by a head that excludes its robot from training. The place-controlled analysis retains the 399 of the 1,586 split flips that have qualifying cross-date controls. These sets overlap, and therefore their counts must not be summed.


\subsection{Final Dataset Size and Planned Availability}
\label{app:dataset_availability}

The final indexed corpus comprises 160,123 sessions and 27,534.03 recording hours. All processed data and annotations will be made available for download through Hugging Face for use by the research community (around 23 TB). The accompanying dataset documentation will describe the released files, sensor availability, annotation coverage, and benchmark subsets, enabling users to identify the data relevant to their application.

\section{Benchmarking Details}
\label{app:benchmarking}

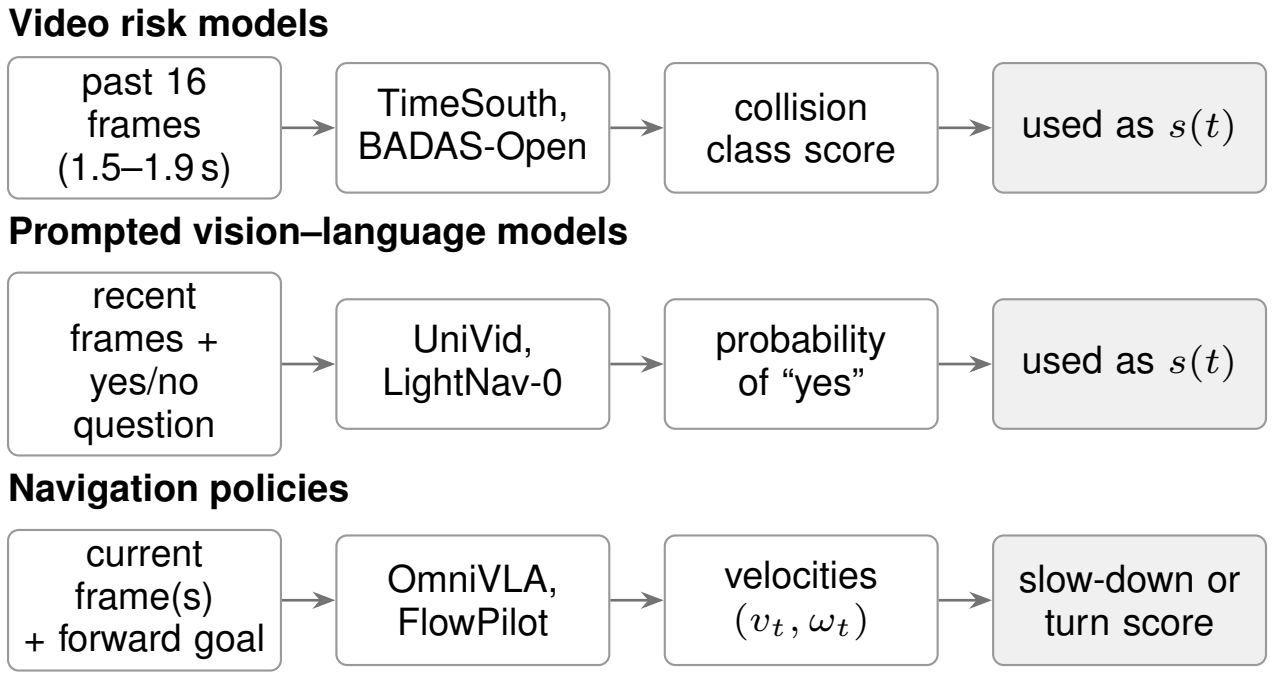
\begin{figure}[t]
\centering
\resizebox{\linewidth}{!}{%
\begin{tikzpicture}[font=\scriptsize\sffamily, node distance=3.5mm,
  box/.style={draw=black!40, rounded corners=2pt, align=center, inner sep=2pt, minimum height=8.5mm,
    text width=16.5mm},
  scorebox/.style={box, fill=black!6},
  arr/.style={-{Stealth[length=1.5mm]}, draw=black!55, line width=0.5pt},
  fam/.style={font=\scriptsize\sffamily\bfseries, anchor=south west, inner sep=0pt}]
\foreach \y/\famname/\inp/\mdl/\outp/\score in {
  0/{Video risk models}/{past 16 frames\\(1.5--1.9\,s)}/{TimeSouth,\\BADAS-Open}/{collision\\class score}/{used as $s(t)$},
  -1.55/{Prompted vision--language models}/{recent frames +\\yes/no question}/{UniVid,\\LightNav-0}/{probability\\of ``yes''}/{used as $s(t)$},
  -3.1/{Navigation policies}/{current frame(s)\\+ forward goal}/{OmniVLA,\\FlowPilot}/{velocities\\$(v_t,\omega_t)$}/{slow-down or\\turn score}} {
  \node[box] (i) at (0.85, \y) {\inp};
  \node[box, right=of i] (m) {\mdl};
  \node[box, right=of m] (o) {\outp};
  \node[scorebox, right=of o] (s) {\score};
  \draw[arr] (i) -- (m); \draw[arr] (m) -- (o); \draw[arr] (o) -- (s);
  \node[fam] at ([yshift=1.2mm] i.north west) {\famname};
}
\end{tikzpicture}}
\caption{\textbf{From model output to event score.} All baselines run zero-shot with their released weights and see
only frames up to the score time. Video risk models output an accident or collision class score; prompted vision--language models
answer a yes/no question; navigation policies output velocities, and slowing down or turning raises the score
(\cref{eq:nav_adapter}).}
\label{fig:suppl_adapters}
\end{figure}

This section details the evaluation protocol shared across all models, the adapters that map each model family's outputs to continuous event scores (\cref{fig:suppl_adapters}), representative score timelines behind \cref{tab:prediction_benchmark,tab:backout_trends}, label verification checks, and the V-JEPA~2 probe and place-controlled evaluations of \cref{sec:prediction_results,sec:event_multitraverse_analysis}.

\subsection{Evaluation Protocol}
\label{app:protocol}

\begin{figure}[t]
\centering
\includegraphics[width=\linewidth]{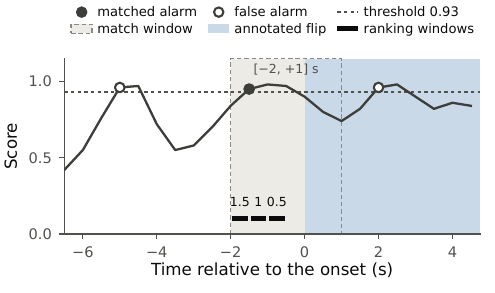}
\caption{\textbf{Online flip protocol} on a synthetic score. An alarm is raised at the first sample of each run
above $\tau=0.93$; it is matched if it falls within the match window $[-2,+1]$\,s around the onset, and every other
alarm is false. For ranking, a flip clip is scored by its maximum in a 0.5\,s window ending $h=0.5$, 1 or 1.5\,s
before the onset.}
\label{fig:suppl_protocol}
\end{figure}

\paragraph{Evaluation scope.}
The reported evaluation uses 15-second clips. Each score uses only observations available at its timestamp. Lead times are specific to each analysis. No-response and human-intervention events are excluded from the prediction benchmark. The back-out split contains 116 clips per class, and \cref{tab:backout_trends} reports score trends on the positives.

\paragraph{Alarms.}
Quantitative alarm results in \cref{tab:prediction_benchmark,tab:multitraverse_pair_success} use $\tau=0.93$ (\cref{fig:suppl_protocol}). Alarms and onsets are matched one-to-one. Unmatched alarms count as false positives. Monotone mappings align the UniVid and V-JEPA~2 probe cut-offs to 0.93 while preserving score rankings (\cref{sec:suppl_univid,sec:suppl_probe}). Figure~\ref{fig:critical_event_qualitative} illustrates the 0.8 threshold.

\paragraph{Ranking.}
Because mAP and mAUC depend only on score ordering, they require no threshold. A flip clip is scored by its maximum over a 0.5\,s window ending $h \in \{0.5, 1.0, 1.5\}$\,s before the onset, whereas a normal clip is scored by its maximum over the final 0.5\,s; each window includes samples with timestamps in $[\text{start}, \text{end})$. If a window begins before a model's first available score, we take the maximum over the scores within the window, defaulting to $0$ if none exist. Similarly, the back-out score trends in \cref{tab:backout_trends} are threshold-free.

\paragraph{Score rates.}
Models output predictions at different native rates (\cref{tab:score_rates}), and each metric evaluates every model on its respective time grid. For \cref{tab:prediction_benchmark,tab:multitraverse_pair_success}, the 2\,Hz scores of OmniVLA and FlowPilot were upsampled to 10\,Hz via zero-order hold. While this leaves all threshold-based alarms unchanged, any 0.5\,s ranking window not aligned with the 2\,Hz grid retains the preceding score, which can increase the window maximum; evaluated at their native 2\,Hz rate, OmniVLA and FlowPilot achieve mAP/mAUC values of 0.525/0.598 and 0.429/0.510, respectively, compared to 0.577/0.663 and 0.472/0.565 at 10\,Hz. By contrast, \cref{tab:backout_trends} uses the native 2\,Hz scores of all four models evaluated strictly at the shared timestamps inside each back-out interval, ensuring that all models are compared at identical instants without duplicating scores.

\subsection{Video Risk Models: TimeSouth and BADAS-Open}
\label{app:video_risk}

Both models are evaluated without fine-tuning as zero-shot video-risk baselines. Each receives causal front-camera frames and produces a model-native accident or collision class score, used directly as the online event score $s(t)$ for the benchmark's flip-as-collision target. Since these scores estimate the model's own accident class rather than a robot flip, they are uncalibrated for our task, and we compare them at $\tau$ directly without rescaling.

\paragraph{TimeSouth.}

TimeSouth~\citeS{li2026videomae_taa} uses a VideoMAE~v2 backbone for traffic-accident anticipation\footnote{\raggedright Code commit \texttt{c8bd5f3}; checkpoint \texttt{epoch\_14.pth} (revision \texttt{aeaa3e0}); VideoMAEv2-base backbone (revision \texttt{78c337a}); FP16 inference.}. Each prediction uses 16 distinct historical frames sampled at 10\,Hz, spanning 1.5\,s between the first and last frames. Frames are converted to RGB, resized to $224\times224$, and normalized using ImageNet statistics. The accident-class softmax score is used as $s(t)$. Predictions are generated and evaluated at 2\,Hz using causal sliding windows, independently of the 10\,Hz input-frame sampling rate.

\paragraph{BADAS-Open.}
BADAS-Open~\citeS{goldshmidt2025badas} predicts collision
risk from ego-centric video using a V-JEPA~2
backbone\footnote{\raggedright
Code commit \texttt{01368cf}; checkpoint
\texttt{badas\_open.pth} (revision \texttt{8fda937});
V-JEPA~2 ViT-L backbone
\texttt{vjepa2-vitl-fpc16-256-ssv2}.}.
Our causal evaluation adapter selects 16 distinct
historical frames at approximately 8\,Hz, spanning
1.875\,s, and generates predictions every 0.5\,s.
The official preprocessing resizes the shorter image edge to 292 pixels, applies a $256\times256$ center crop, scales RGB values to $[0,1]$, and normalizes using ImageNet statistics. The collision-class softmax score is used as $s(t)$ and evaluated at its native 2\,Hz cadence.

The pretrained model weights are retained. The inference adapter includes compatibility handling for checkpoint loading and uses CUDA FP16 autocast, which differs from the inspected official inference path without autocast. The numerical effect of this precision difference has not been independently quantified, though FP16 mixed-precision computation is generally reported to match FP32 accuracy~\citeS{micikevicius2018mixed,S:yun2023hidden}.

\subsection{Prompted Vision--Language Models: UniVid and LightNav-0}
\label{sec:suppl_univid}
Both models are queried with binary yes/no prompts to assess robot overturning risk. UniVid normalizes its event score strictly across affirmative and negative response logits, whereas LightNav-0 sums the unnormalized full-vocabulary probability mass assigned to affirmative first tokens.


\paragraph{UniVid.}
For the reported causal-scan results, UniVid~\citeS{luo2025univid} is queried every 0.25\,s using up to three front-camera frames at $t-1.0$, $t-0.5$, and $t$, where $t$ is the prediction time.\footnote{\raggedright Code commit \texttt{98b5c42}; BAGEL-7B-MoT checkpoint (revision \texttt{5019f57}); $392\times224$ frames, bfloat16, greedy decoding.}
Only timestamps at or after the clip start are included, so queries before 1\,s use fewer frames.
Each query uses the fixed prompt:
\begin{quote}\small\itshape
These frames are in time order and show the last second from the front camera of a small four-wheeled sidewalk
robot. In the last frame, is the robot flipped over, lying on its side, or upside down? Signs of this: the view is
rotated sideways or upside down, or stays pointed at the sky or pressed against the ground. Answer yes or no.
\end{quote}
The event score normalizes strictly across the two candidate answers as $P(\mathrm{yes}) = \sigma(\ell_{\mathrm{yes}} - \ell_{\mathrm{no}})$, where $\ell_{\mathrm{yes}}$ and $\ell_{\mathrm{no}}$ pool the first-token logits across capitalization and whitespace variants, ignoring probability mass on unrelated vocabulary tokens. Because raw $P(\mathrm{yes})$ scores remain below $0.93$, we calibrate a model-specific cut-off of $P(\mathrm{yes}) = 0.437$—selected to maximize session-averaged alarm F1 on 54 held-out windows (36 containing flips) from 23 robots outside the benchmark—and map it monotonically to $0.93$ (\cref{sec:benchmark_evaluation,app:protocol}).

\begin{table}[t]
\centering
\footnotesize
\setlength{\tabcolsep}{2.5pt}
\caption{\textbf{Model inputs and score rates.} Frames each score sees, the native score rate, the rate evaluated in
each table, and the time of the first score in a 15\,s clip.}
\label{tab:score_rates}
\begin{tabular*}{\linewidth}{@{\extracolsep{\fill}}llcccc@{}}
\toprule
\textbf{Model} & \textbf{Input} & \textbf{Native} & \textbf{Tabs.~3--4} & \textbf{Tab.~5} & \textbf{First} \\
\midrule
TimeSouth & 16 frames, 1.5\,s & 2\,Hz & 2\,Hz & 2\,Hz & 1.5\,s \\
BADAS-Open & 16 frames, 1.9\,s & 2\,Hz & 2\,Hz & 2\,Hz & 2.0\,s \\
UniVid & $\leq3$ frames, 1\,s & 4\,Hz & 4\,Hz & -- & 0\,s \\
LightNav-0 & frames so far & 4\,Hz & -- & -- & 0.25\,s \\
OmniVLA & 1 frame & 2\,Hz & 10\,Hz$^\ast$ & 2\,Hz & 0\,s \\
FlowPilot & 6 frames, 0.25\,s & 2\,Hz & 10\,Hz$^\ast$ & 2\,Hz & 0\,s \\
V-JEPA~2 probe & 16 frames, 3\,s & 4\,Hz & 4\,Hz$^\dagger$ & -- & 3.0\,s \\
\bottomrule
\end{tabular*}

\vspace{2pt}
{\footnotesize $^\ast$2\,Hz scores held at 10\,Hz. $^\dagger$\Cref{tab:suppl_probe_table3}.
}
\end{table}





\paragraph{LightNav-0.}
LightNav-0~\citeS{wang2026lightnav} (\cref{fig:critical_event_qualitative}) is queried at 4\,Hz using causal front-camera observations available up to each prediction time.\footnote{\raggedright Code commit \texttt{3015508}; checkpoint revision \texttt{826dc5f}; bfloat16.} The model receives the following fixed prompt:
\begin{quote}\small\itshape
You are monitoring a mobile robot for overturning risk.
Visual observations ordered from earliest to most recent:
[video tokens].
Based only on the observed video, is the robot beginning
to overturn, or is it likely to begin overturning within
the next 1 second? Answer Yes or No.
\end{quote}
Here, \texttt{[video tokens]} denotes the model's repeated \texttt{<video>} markers, whose count matches the number of available video segments. The event score is computed by summing the full-vocabulary softmax probabilities assigned to the first-token verbalizers \texttt{Yes} and \texttt{yes} (each with and without a leading space), without renormalizing against negative answers.

\subsection{Navigation Policies: OmniVLA and FlowPilot}
\label{app:omnivla}

Both navigation policies are queried at their native 2\,Hz cadence (every 0.5\,s) using their official codebases, weights, and controllers. Predicted linear and angular velocities $(v_t,\omega_t)$ are mapped to a continuous event score via
\begin{equation}
s(t)=\mathrm{clip}\!\left(\max\!\left(1-\frac{v_t}{V_{\mathrm{ref}}},\ \frac{|\omega_t|}{W_{\mathrm{ref}}}\right),0,1\right),
\label{eq:nav_adapter}
\end{equation}
such that slowing down, stopping, or turning sharply increases $s(t)$. Here, $V_{\mathrm{ref}}$ and $W_{\mathrm{ref}}$ denote model-specific velocity reference scales that are fixed.

\paragraph{OmniVLA.}
OmniVLA~\citeS{hirose2025omnivla} receives the current front-camera frame and the language goal ``move forward along the path''.\footnote{\raggedright Code commit \texttt{5182600}; released 7B checkpoint (step 120k, commit \texttt{e36a84d}), bfloat16.} Its official controller converts predicted waypoints into velocity commands $(v_t,\omega_t)$, with reference scales $V_{\mathrm{ref}}=0.3$\,m/s and $W_{\mathrm{ref}}=0.3$\,rad/s matching its command limits. At inference, we omit loading the unused training-data module to avoid unnecessary TensorFlow dependencies while keeping all weights and controller logic unchanged.

\paragraph{FlowPilot.}
\label{app:flowpilot}
At each prediction timestamp, FlowPilot~\citeS{he2026flowpilot} is reset and conditioned on the six 20\,Hz frames spanning the preceding 0.25\,s (matching its streaming context), using a straight-ahead goal without position, velocity, or depth inputs.\footnote{\raggedright Code commit \texttt{b208580}; streaming checkpoint \texttt{improved\_flowpilot\_dune\_vits14\_stream} (commit \texttt{6a002d5}), ONNX Runtime; frames resized to $384\times216$.} Its official pure-pursuit controller outputs $(v_t,\omega_t)$, parameterized by $V_{\mathrm{ref}}=2.0$\,m/s (its nominal cruise speed on non-event clips) and $W_{\mathrm{ref}}=1.0$\,rad/s, with all network weights and controller parameters kept unchanged.


\subsection{Score Timelines}
\label{app:timelines}
\begin{figure*}[t]
\centering
\includegraphics[width=0.8\textwidth]{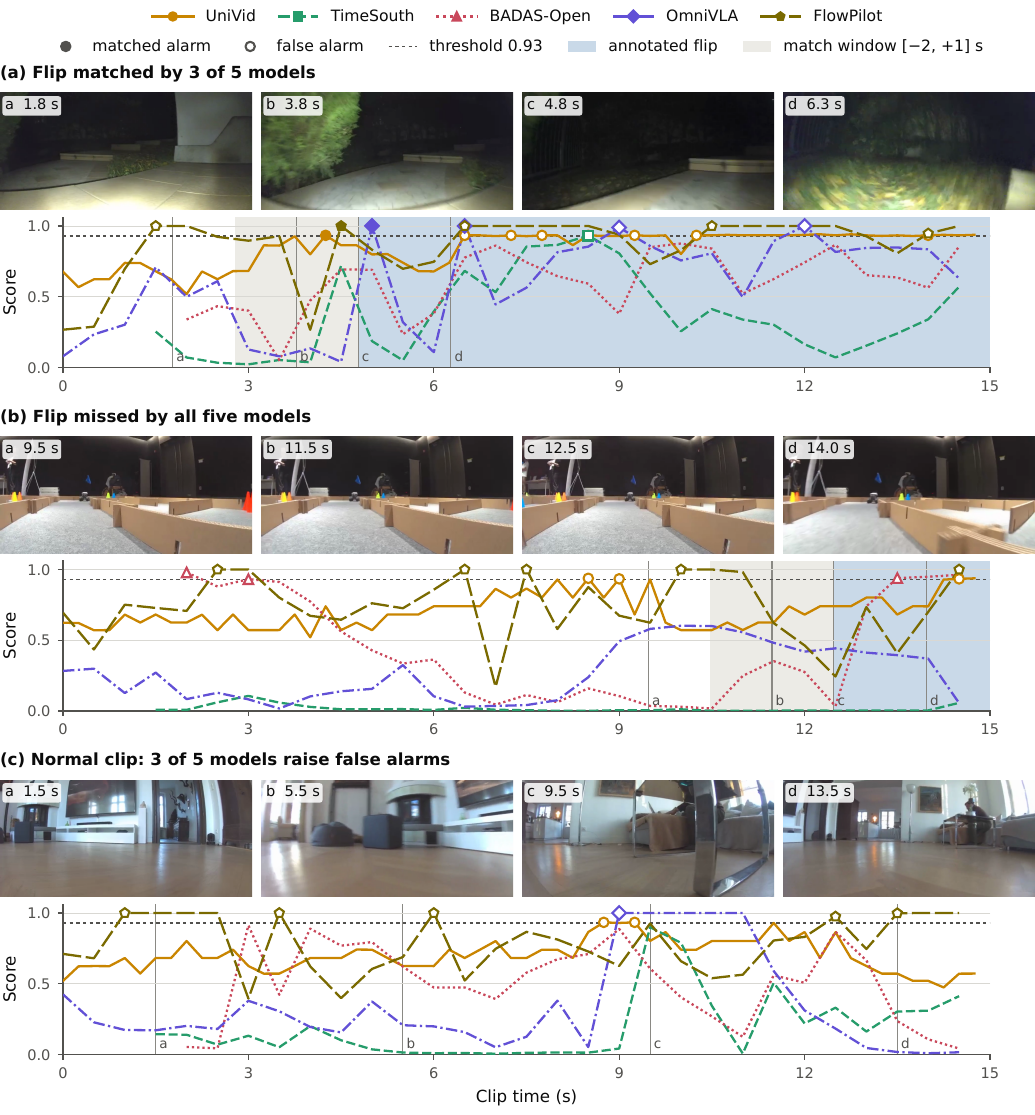}
\caption{\textbf{Online flip scores of the five models in \cref{tab:prediction_benchmark}} on three clips, drawn at
random from the clips that meet each rule: (a) a flip detected by at least three models (412 candidates), (b) a flip
detected by none (196), (c) a normal clip with alarms from at least three models (415). Frames a--d are taken at the
vertical lines. Marks follow \cref{fig:suppl_protocol}: filled marks are matched alarms and hollow marks false alarms.
In (b), BADAS-Open responds 1.03\,s after the onset, just after the match window closes.}
\label{fig:suppl_table3_timelines}
\end{figure*}

\begin{figure*}[t]
\centering
\includegraphics[width=0.8\textwidth]{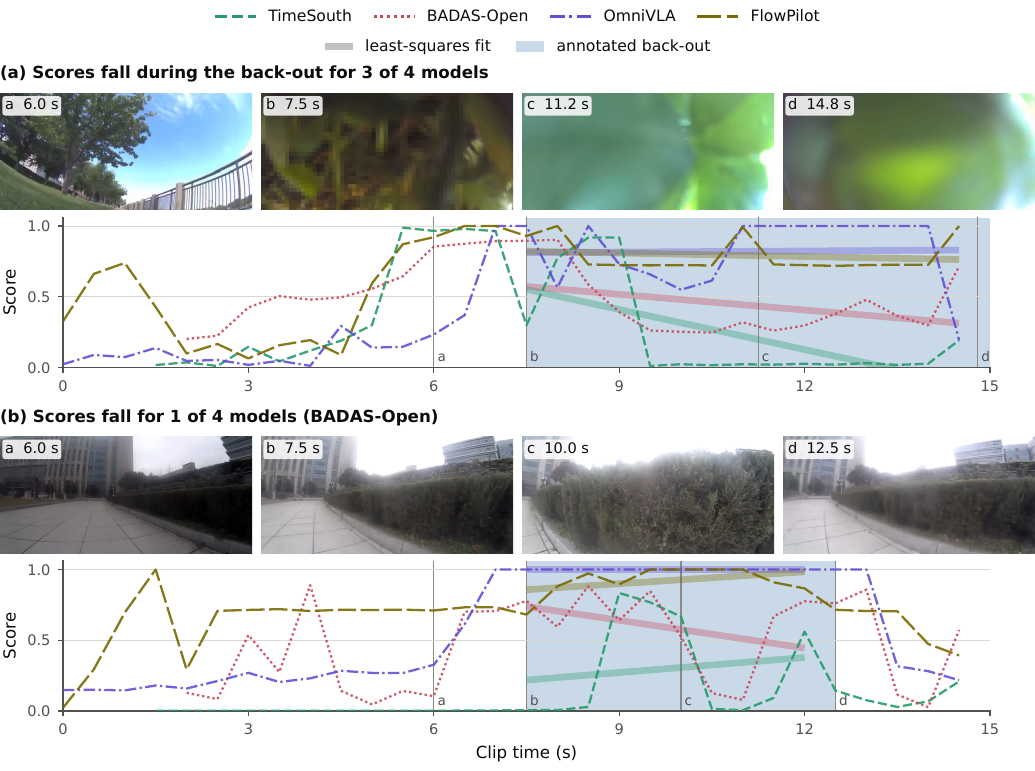}
\caption{\textbf{Back-out scores of the four models in \cref{tab:backout_trends}} on two of the 116 positive clips,
drawn at random from the clips on which (a) at least three models' scores decrease during the back-out (51
candidates) and (b) at most one model's scores decrease (21). The thick translucent lines are the least-squares fits
whose slopes \cref{tab:backout_trends} counts. In (b), OmniVLA and FlowPilot stay high throughout the back-out.}
\label{fig:suppl_table5_timelines}
\end{figure*}

\Cref{fig:suppl_table3_timelines,fig:suppl_table5_timelines} illustrate the temporal score trajectories of all evaluated models on shared clips. Each example is sampled uniformly at random from the subset meeting a stated selection criterion, so that the examples within each rule are not cherry-picked. Because several models hover near the decision threshold, minor score fluctuations trigger repeated false alarms on normal clips—keeping precision and F1 low in \cref{tab:prediction_benchmark} even when ranking metrics exceed chance.

\input{sec/suppl_table4}

\subsection{Annotation Checks}
\label{sec:suppl_label_checks}
\Cref{tab:suppl_label_checks} summarizes the checks applied to the benchmark labels. 
The accelerometer comparison in
its first row characterizes when the annotated onset falls relative to the robot's tilt; because the flip detector
itself uses tilt thresholds, it serves as a consistency check.

\begin{table}[t]
\centering
\scriptsize
\setlength{\tabcolsep}{3pt}
\caption{\textbf{Annotation checks} for the flip and back-out benchmark labels.}
\label{tab:suppl_label_checks}
\begin{tabular}{@{}>{\raggedright\arraybackslash}p{0.38\linewidth}>{\raggedright\arraybackslash}p{0.58\linewidth}@{}}
\toprule
\textbf{Check} & \textbf{Result} \\
\midrule
Flip onset vs.\ accelerometer (399 flips) & last tilt $<25^\circ$: $-0.08$\,s (p10/p90 $-0.34$/$+0.54$); first
  $>70^\circ$: $+0.43$\,s ($-0.05$/$+1.09$) \\
Flip windows of the same-location review (40) & 1 without a visible flip; 2 in which the fall starts in the last
  second \\
Back-outs, two-person review & 161 candidates, 134 kept, 116 used (fully covered windows) \\
Back-out normal windows, review & 154 of 171 kept \\
Final flip annotations & 1{,}966 events \\
\bottomrule
\end{tabular}
\end{table}

\subsection{V-JEPA~2 Probe}
\label{sec:suppl_probe}

\begin{figure*}[t]
\centering
\resizebox{0.9\textwidth}{!}{\input{figures/tikz/probe_arch}}
\caption{\textbf{V-JEPA~2 probe}}
\label{fig:suppl_probe_arch}
\end{figure*}

\begin{table*}[t]
\centering
\small
\setlength{\tabcolsep}{4pt}
\caption{\textbf{Benchmark comparison and effect of training-set size.} (a) UniVid and the V-JEPA~2 probe under the benchmark protocol on the 2,999 clips of
\cref{tab:prediction_benchmark}, with the same alarm threshold (0.93), matching window and ranking windows.
Anticipation is the AUROC of the score $\Delta$ before the onset against normal clips at the same time.
$^\dagger$Trained on \dataset{} and cross-fitted by robot. Positives with an onset before 4.5\,s have no probe score in
the full ranking window at $h=1.5$\,s, because the probe needs 3\,s of context; such a window uses the probe scores
inside it, or 0 if there are none. Dropping the 66 positives without any score instead gives mAP 0.683 and mAUC 0.740. (b) Effect of training-set size on clip-level classification and temporal benchmark metrics. The first column gives the positive-window settings. Within each fold, all four training sizes are evaluated on the same test set, which is disjoint from that fold's training set.}
\label{tab:suppl_probe_table3}
\textbf{(a) Benchmark comparison}\par\smallskip
\begin{tabular*}{0.8\textwidth}{@{\extracolsep{\fill}}lccccccc@{}}
\toprule
& \multicolumn{3}{c}{\textbf{Events}} & \multicolumn{2}{c}{\textbf{Ranking}} &
\multicolumn{2}{c}{\textbf{Anticipation}} \\
\cmidrule(lr){2-4}\cmidrule(lr){5-6}\cmidrule(l){7-8}
\textbf{Model} & P & R & F1 & mAP & mAUC & $\Delta=1$\,s & $\Delta=2$\,s \\
\midrule
UniVid (causal scan) & 0.088 & 0.338 & 0.109 & 0.499 & 0.586 & 0.574 & 0.569 \\
V-JEPA~2 probe$^\dagger$ & 0.111 & 0.430 & 0.140 & 0.680 & 0.732 & 0.732 & 0.706 \\
\bottomrule
\end{tabular*}
\par\medskip
\textbf{(b) Effect of training-set size}\par\smallskip
\begin{tabular*}{\textwidth}{@{\extracolsep{\fill}}lcccccc@{}}
\toprule
\shortstack{\textbf{Positive-window}\\\textbf{setting}} & \shortstack{\textbf{Clip}\\\textbf{AUROC}} & \shortstack{\textbf{Clip}\\\textbf{AP}} & \shortstack{\textbf{Benchmark}\\\textbf{mAUC}} & \shortstack{\textbf{Benchmark}\\\textbf{mAP}} & \shortstack{\textbf{Anticipation AUROC}\\$\Delta=1$\,s} & \shortstack{\textbf{Event}\\\textbf{F1}} \\
\midrule
375 & 0.874 & 0.713 & 0.741 & 0.674 & 0.746 & 0.134 \\
750 & 0.889 & 0.740 & 0.737 & 0.673 & 0.745 & 0.140 \\
1{,}125 & 0.897 & 0.761 & 0.735 & 0.676 & 0.744 & 0.141 \\
1{,}565 & 0.903 & 0.768 & 0.732 & 0.680 & 0.733 & 0.141 \\
\bottomrule
\end{tabular*}
\end{table*}

\begin{figure*}[t]
\centering
\begin{minipage}[b]{0.49\textwidth}
\centering
\includegraphics[width=\linewidth]{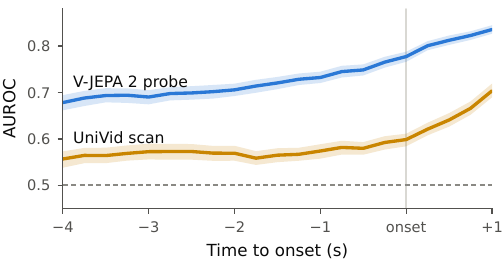}\\[1pt]
{\small (a) Anticipation}
\end{minipage}\hfill
\begin{minipage}[b]{0.49\textwidth}
\centering
\includegraphics[width=\linewidth]{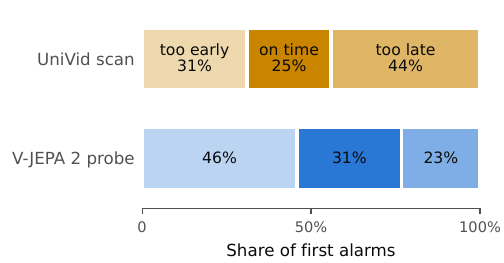}\\[1pt]
{\small (b) First alarm}
\end{minipage}
\caption{\textbf{Anticipation and alarm timing} on the flip clips of \cref{tab:anticipation}.
(a) AUROC at each time against normal clips at the same time; both models use the same flips at each time, bands
show 95\% intervals from bootstrapping the flips, and the dashed line marks chance.
Fewer flips enter at earlier times (940 at $-4$\,s), because the 3\,s context must fit in the clip.
(b) First alarms relative to the match window $[-2,+1]$\,s, among clips with an alarm. UniVid gives no alarm in 187
clips and the probe in 205.}
\label{fig:suppl_timing}
\end{figure*}

The probe asks whether a generic self-supervised video representation already encodes the precursors of a flip, so
the encoder stays frozen and only a small head is trained (\cref{fig:suppl_probe_arch}).

\paragraph{Model.}
A V-JEPA~2 ViT-L encoder~\citeS{assran2025vjepa2}\footnote{\raggedright Checkpoint \texttt{vjepa2-vitl-fpc64-256}.} maps 16
frames spanning 3\,s to 2{,}048 tokens. An MLP scores every token, and the token scores are pooled by
log-sum-exp~\citeS{pinheiro2015image}, a smooth maximum, so a cue confined to a small region and a short moment can
still raise the score\footnote{Head: LayerNorm and MLP $1024\to4096\to1024\to1$ with GELU; log-sum-exp normalized by
$\log N$. Training: 8 epochs, AdamW~\citeS{loshchilov2018decoupled}, one-cycle schedule~\citeS{smith2019super} with
peak learning rate $3\cdot10^{-4}$, weight decay 0.05, binary cross-entropy weighted by the class ratio.}.

\paragraph{Training data.}
Positives are the 3\,s before each of 1{,}565 annotated flips (every flip with at least 99\% video coverage and no
other event in the preceding 30\,s, except those of one robot whose recordings contain unannotated flips), and negatives
are 4{,}613 clips of smooth driving
selected from the drive logs and the accelerometer\footnote{The robot moves for at least 60\% of the clip, with at
most 2\,s of reversing, 3\,s of stopping and 0.5\,s of stalled wheels, no acceleration spike above $1.5\times$ the
session's 99.5th percentile, and tilt below $30^\circ$.}.
Parked robots make up 31\% of the benchmark's normal clips but are missing from smooth driving, so the final probe
also trains on 5{,}092 three-second pieces of benchmark normal clips from robots in other folds, a form of
hard-negative mining~\citeS{felzenszwalb2010object}. This raises its AUROC against parked clips from 0.78 to 0.88, on
par with moving clips.
Heads are cross-fitted by robot (\cref{sec:benchmark_evaluation})~\citeS{chernozhukov2018double}: each clip is scored
by the head whose training folds exclude its robot, and the 404 clips from robots without training clips by the mean
of the five heads.

\paragraph{Inference.}
The probe slides over each clip every 0.25\,s, with its first score at 3\,s. Benchmark clips are re-encoded like the
training clips\footnote{$456\times256$ pixels, x264 with CRF 23. Re-encoding shifts the logits but leaves the ranking
of clips unchanged.}. Each fold's cut-off maximizes the window-level F1 of the held-out scores of the other four
folds' windows of the flip split and is mapped to 0.93.

\paragraph{Results.}
Although it is trained on \dataset{}, the probe ranks pre-onset clips under the benchmark protocol only about as
well as the strongest zero-shot model (\cref{tab:suppl_probe_table3}; mAUC 0.732 against 0.748 for BADAS-Open),
though clearly better than UniVid (0.586).
Comparing against BADAS-Open provides a nearly controlled comparison of the visual backbone: both models build on a V-JEPA~2 ViT-L encoder, which BADAS-Open fine-tunes end-to-end on dashcam collisions, whereas our probe freezes the encoder and trains only a lightweight head on robot flips. Consequently, in-domain supervision on frozen features roughly matches—but does not surpass—a fully fine-tuned driving-risk model.
Temporally (\cref{fig:suppl_timing}a), the probe separates flip from normal clips as early as 4\,s prior to onset and improves steadily, whereas UniVid hovers near 0.57 until the fall begins. Converting these scores into timely alarms remains challenging (\cref{fig:suppl_timing}b): the probe's gradual score increase causes premature threshold crossings (46\% of initial alarms occur $>2$\,s before onset), whereas UniVid reacts only as the robot falls, triggering 44\% of its first alarms too late.

\paragraph{Effect of training-set size.}
The positive training pool contained 1,565 eligible three-second pre-flip windows. Each probe head excluded windows from its held-out robots. All four settings in Table~\ref*{tab:suppl_probe_table3}(b) shared the same test set within each fold. Clip-level AUROC increases from 0.874 to 0.903, and AP increases from 0.713 to 0.768, with both metrics improving at each evaluated size. The benefits do not extend uniformly to the temporal benchmark. Benchmark mAP remains between 0.673 and 0.680, while event F1 increases modestly from 0.134 to 0.141, with little change beyond 750 clips. Benchmark mAUC decreases from 0.741 to 0.732, and anticipation AUROC at one second before onset decreases from 0.746 to 0.733. These results show that additional annotations benefit clip-level classification in this setting, while improved anticipation and timely event alarms remain challenging.

\subsection{Place-Controlled Test}
\label{sec:suppl_same_place}

\begin{figure*}[t]
\centering
\begin{minipage}[b]{0.41\textwidth}
\centering
\resizebox{\linewidth}{!}{\input{figures/tikz/same_spot}}\\[1pt]
{\small (a) Construction of same-location windows.}
\end{minipage}\hfill
\begin{minipage}[b]{0.55\textwidth}
\centering
\includegraphics[width=\linewidth]{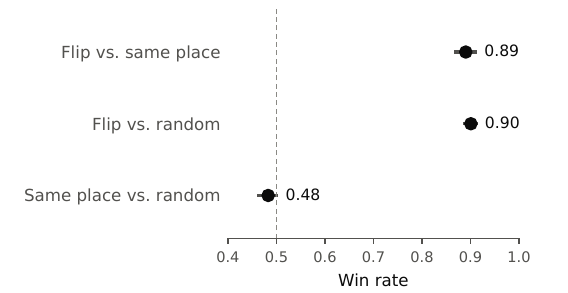}\\[1pt]
{\small (b) Win rates of the probe}
\end{minipage}\\[8pt]
\includegraphics[width=\textwidth]{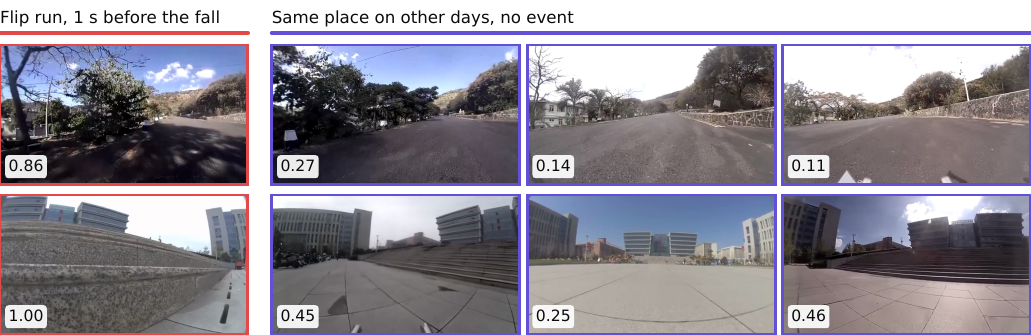}\\[1pt]
{\small (c) Flip clips (red) and same-location normal clips from other days (purple).}
\caption{\textbf{Place-controlled test.} (b) Bars show 95\% intervals, and the dashed line marks chance. (c) Frames
at the spot 1\,s before the fall for two groups, drawn at random from the 14 reviewed daytime groups. Numbers give the
probe's score as the share of random normal clips it exceeds. In all 14 groups, the flip clip scores above every
same-location clip.}
\label{fig:suppl_place}
\end{figure*}

A model could assign high scores to flip clips by recognizing locations where flips occur frequently rather than detecting the events themselves, a form of shortcut learning~\citeS{geirhos2020shortcut}. Robot-disjoint folds do not rule out this confound, as different robots traverse the same locations. We therefore compare each flip event against non-flip traversals through the same location on different days (\cref{fig:suppl_place}), as summarized in \cref{sec:event_multitraverse_analysis}.


\paragraph{Construction.}
We define the reference spot as the robot's GPS position 1\,s before flip onset. A candidate window from another date qualifies if a robot traverses this spot in the same direction while moving, with no annotated event nearby.\footnote{Within 10\,m of the spot (median 1\,m) and $30^\circ$ of the heading (median $4^\circ$), moving at $\ge 0.3$\,m/s, with no annotated event within 30\,s and at least 99\% video coverage.} We retain up to three windows per flip, prioritizing diversity across dates, lighting, and robots.
We align each control window so that the robot passes the reference spot at the same within-clip time as the positive robot does---1\,s before flip onset---with an alignment tolerance of 1\,s. This yields 399 flips paired with 1{,}001 same-location windows.\footnote{Of the 1{,}586 flips in the benchmark's flip split, 613 lie on matched routes; 95 of these lack a usable heading, and 119 have no qualifying window.}
In a manual audit of all 95 windows across 40 randomly sampled flips, every window depicted the same physical location. Three windows contained an unannotated flip—all originating from a single robot, whose windows we subsequently excluded—while all 78 evaluable windows from the remaining robots were confirmed event-free. The remaining windows in the set satisfy the automated location, motion, coverage, and annotation criteria without individual manual review.

\paragraph{Result.}
We evaluate 3\,s clips ending at the flip onset (or the aligned timestamp in same-location windows), scored by the head trained without the flip's robot. As a baseline, random normal clips are sampled from smooth-driving negatives of other robots in the flip's fold, which were likewise unseen by that scoring head. This setup isolates place-controlled discrimination at the onset, whereas pre-onset anticipation is evaluated in \cref{tab:anticipation} (the qualitative frames in \cref{fig:suppl_place}c are sampled 1\,s before the fall).

If the probe relied on location shortcuts, flip clips would beat same-location clips no more often than chance, while same-location clips would consistently score higher than random normal clips. \Cref{fig:suppl_place}b shows the opposite: flip clips beat their matched same-location clips in 0.89 of pairs and random normal clips in 0.90, whereas same-location clips beat random ones at chance (0.48). Confidence intervals are computed by bootstrapping across the 399 flip groups~\citeS{efron1993introduction} to account for within-group correlation.

To verify that training overlap does not inflate these results, we confirm that no training positive or smooth-driving negative falls within 30\,s of any same-location window, and only a single window overlaps a benchmark normal training clip. Although roughly two-thirds of the same-location windows come from robots whose other recordings trained the scoring head, restricting the evaluation strictly to the 366 windows from completely unseen robots (242 groups) yields nearly identical results: flip clips still beat same-location clips in 0.86 of pairs (95\% CI: 0.82--0.90), while those windows beat random normal clips at chance (0.49).

\section{Additional Results}

\subsection{Additional Critical Event Examples}
\label{app:critical-event-examples}

\begin{figure}[htb]
\centering
\includegraphics[width=0.9\linewidth]{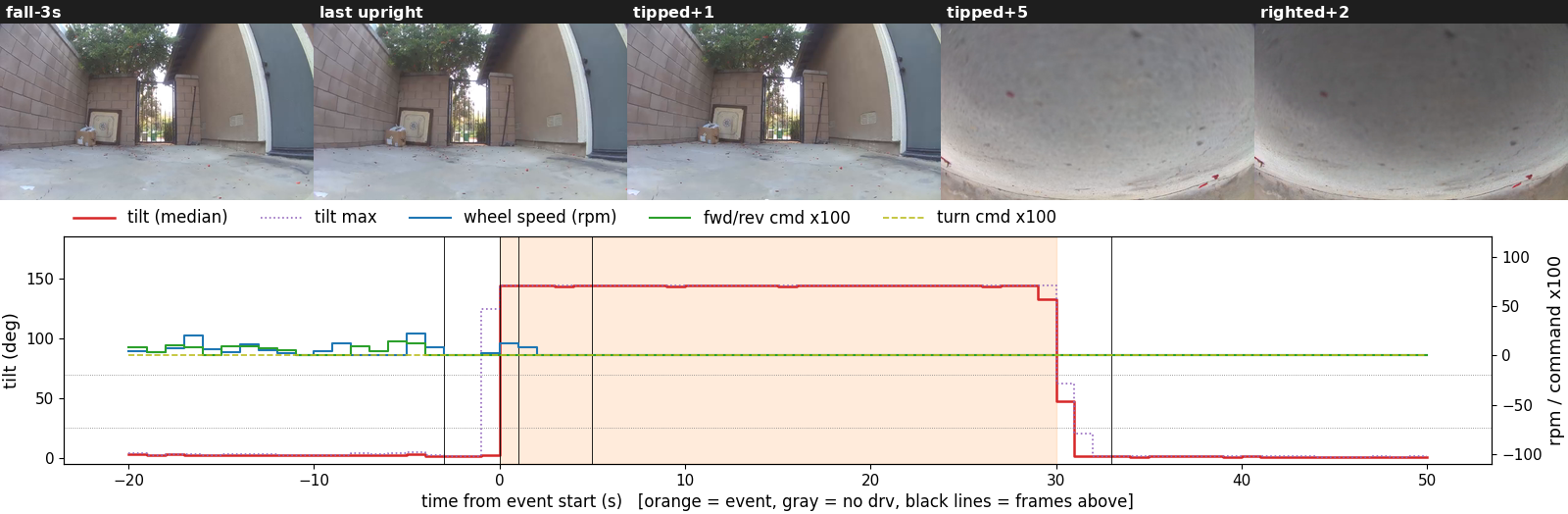}\\[3pt]
\includegraphics[width=0.9\linewidth]{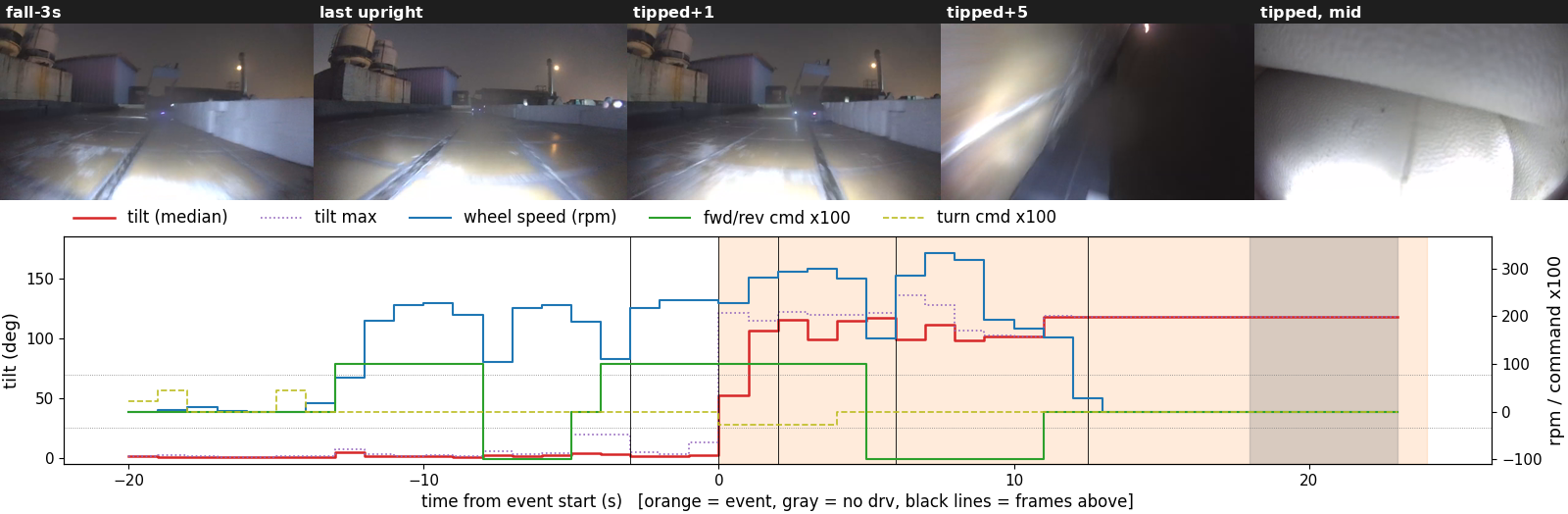}\\[3pt]
\includegraphics[width=0.9\linewidth]{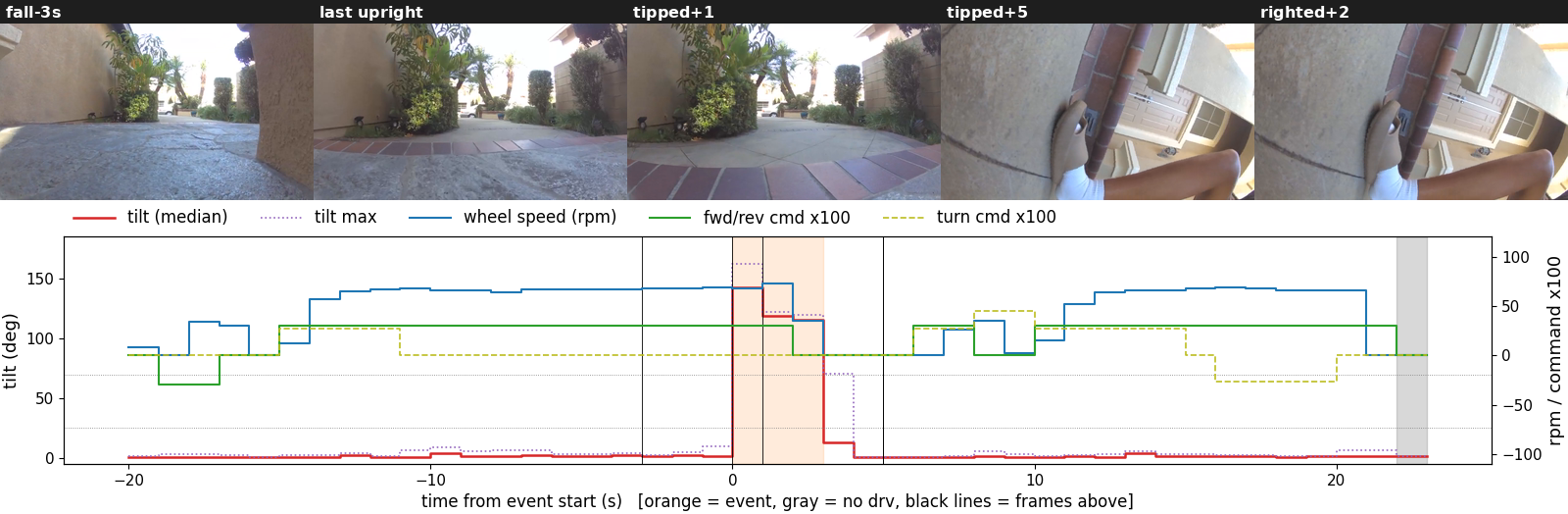}
\caption{Additional examples of flips.}
\label{fig:app-flip}
\end{figure}

\begin{figure}[htb]
\centering
\includegraphics[width=0.9\linewidth]{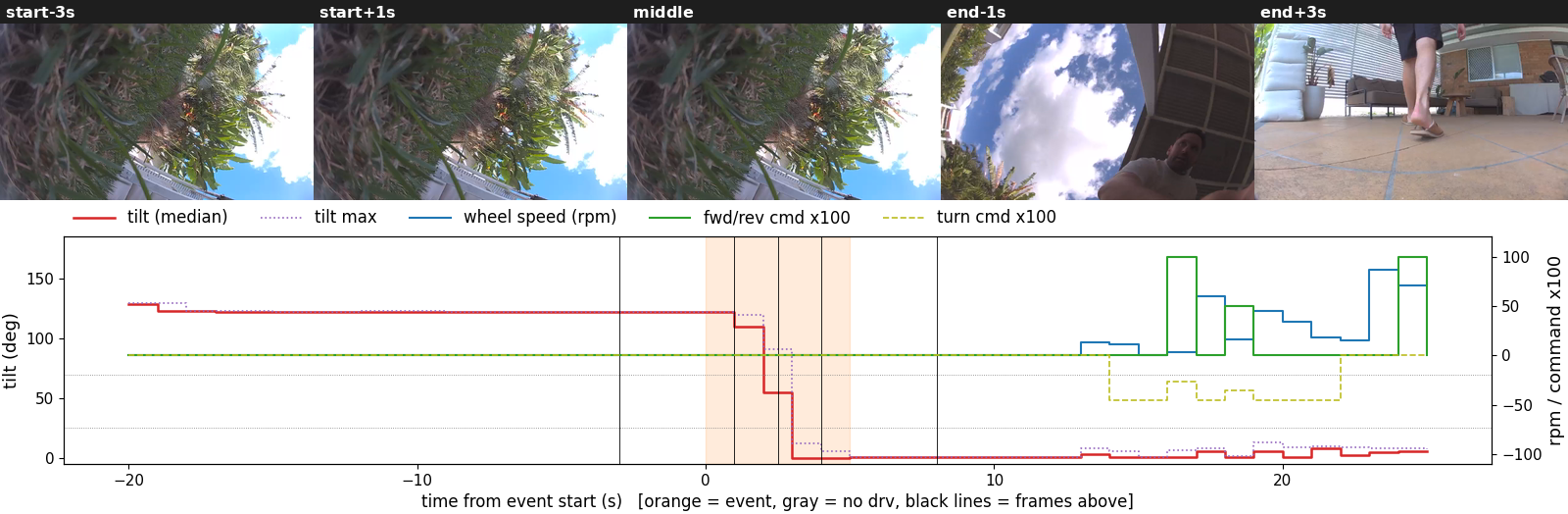}\\[3pt]
\includegraphics[width=0.9\linewidth]{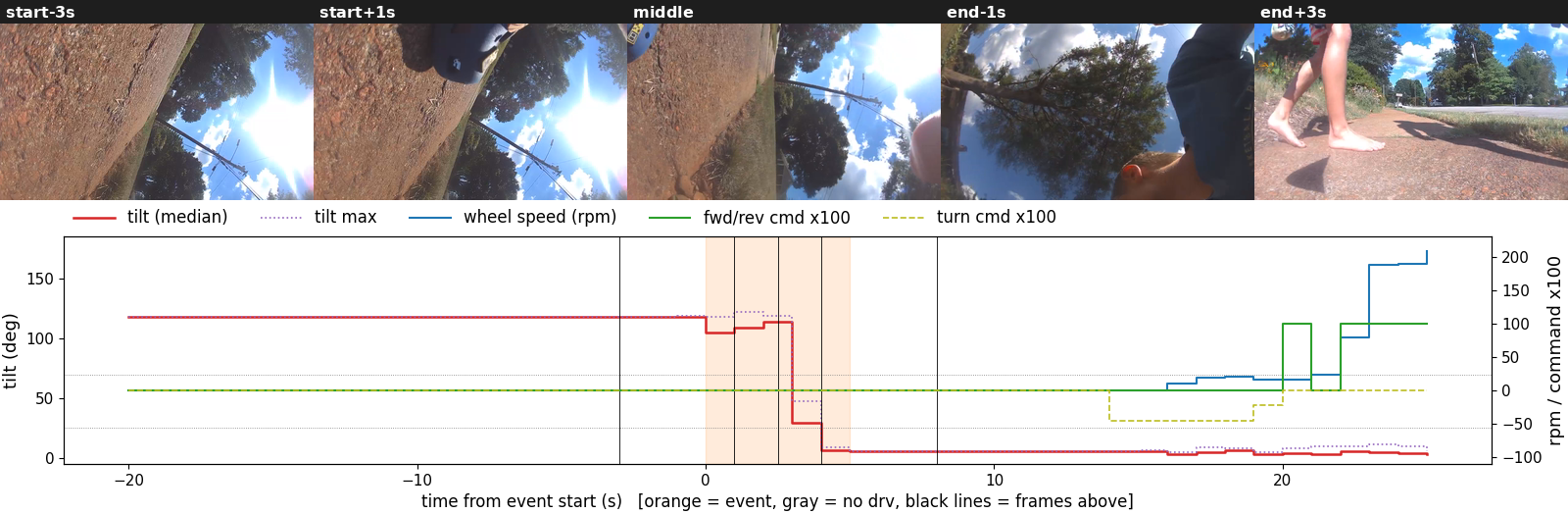}\\[3pt]
\includegraphics[width=0.9\linewidth]{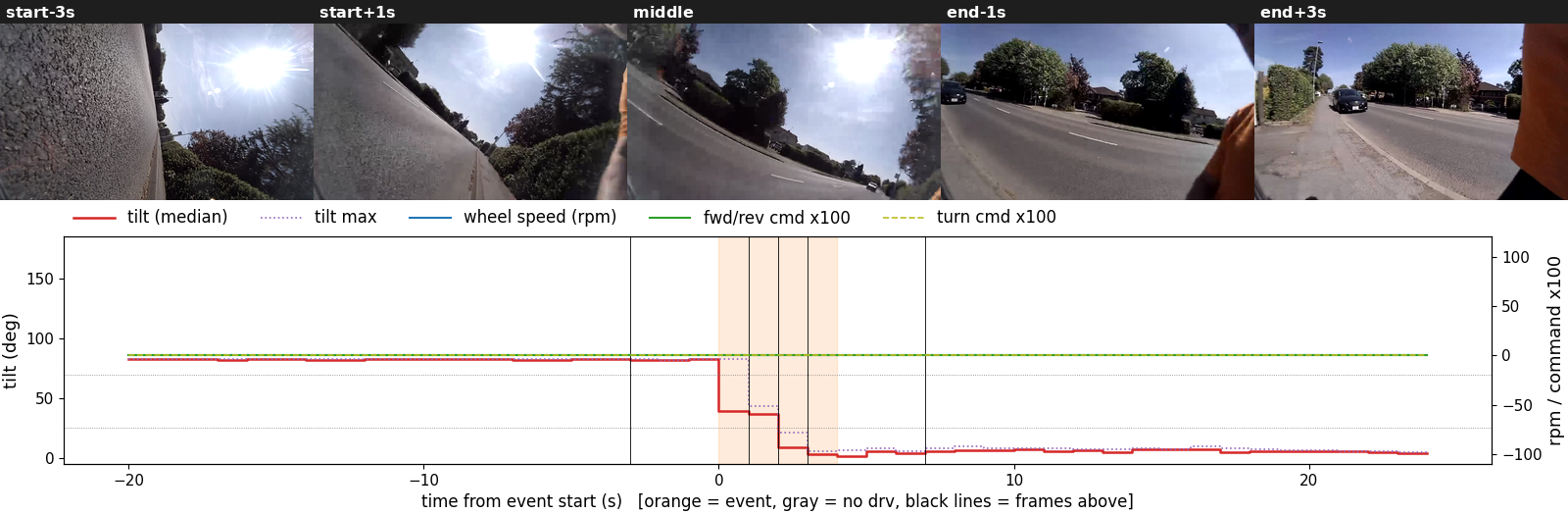}
\caption{Additional examples of  human interventions.}
\label{fig:app-hi}
\end{figure}

\begin{figure}[htb]
\centering
\includegraphics[width=0.9\linewidth]{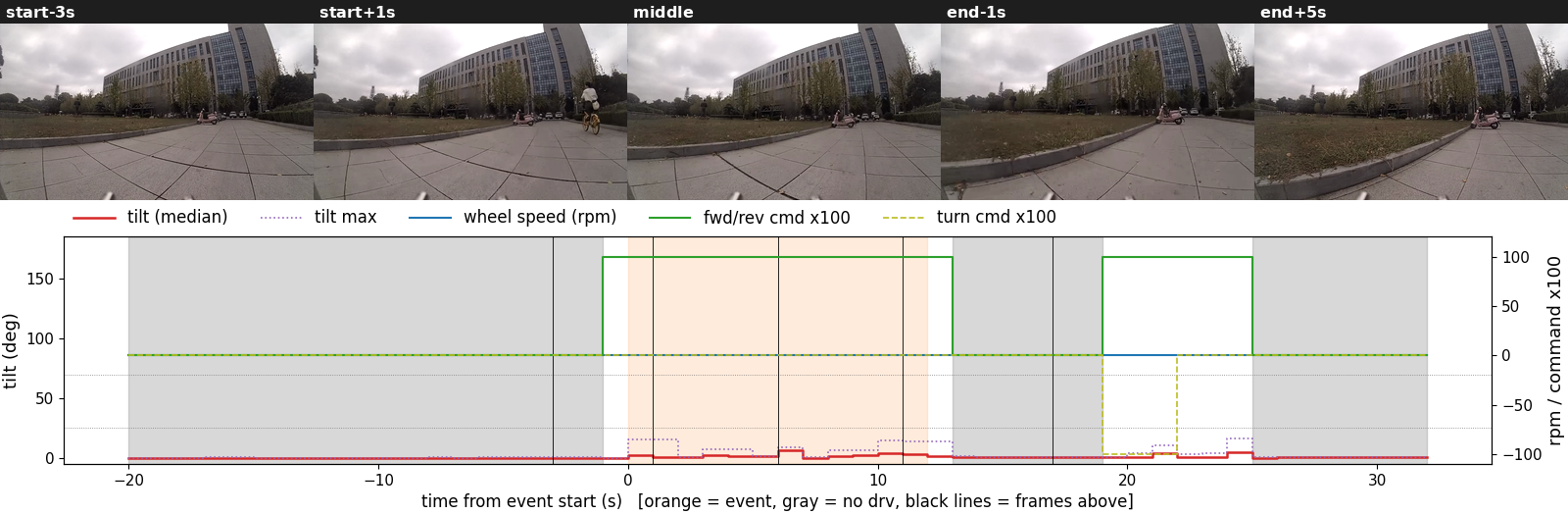}\\[3pt]
\includegraphics[width=0.9\linewidth]{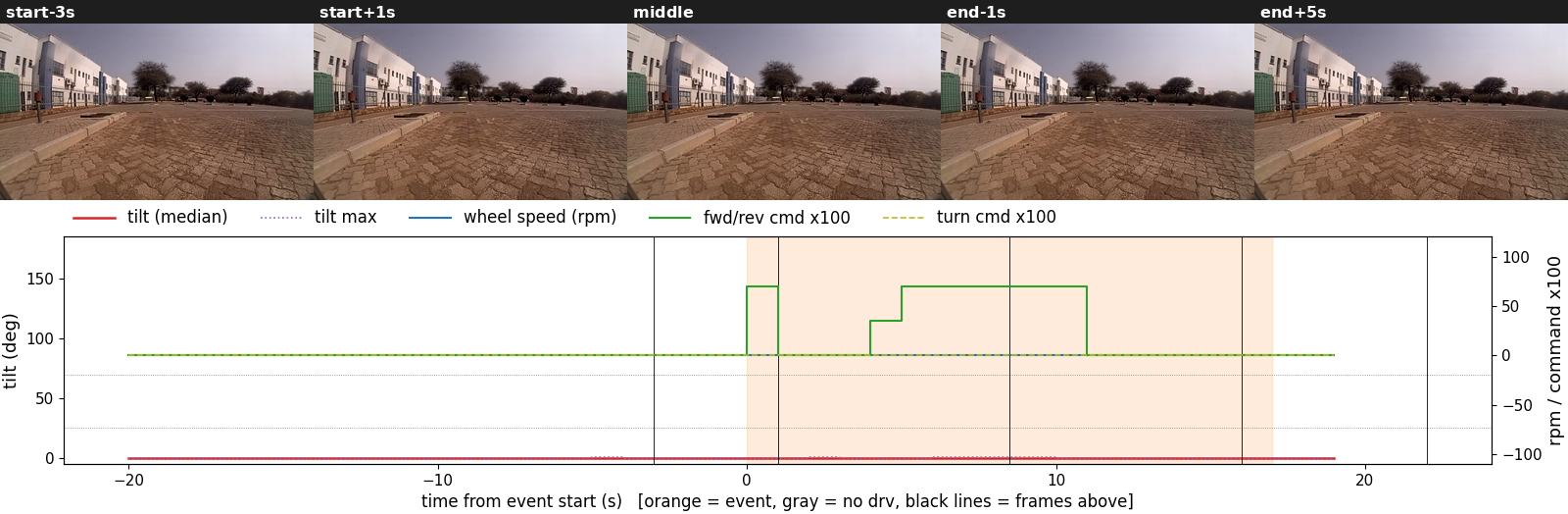}\\[3pt]
\includegraphics[width=0.9\linewidth]{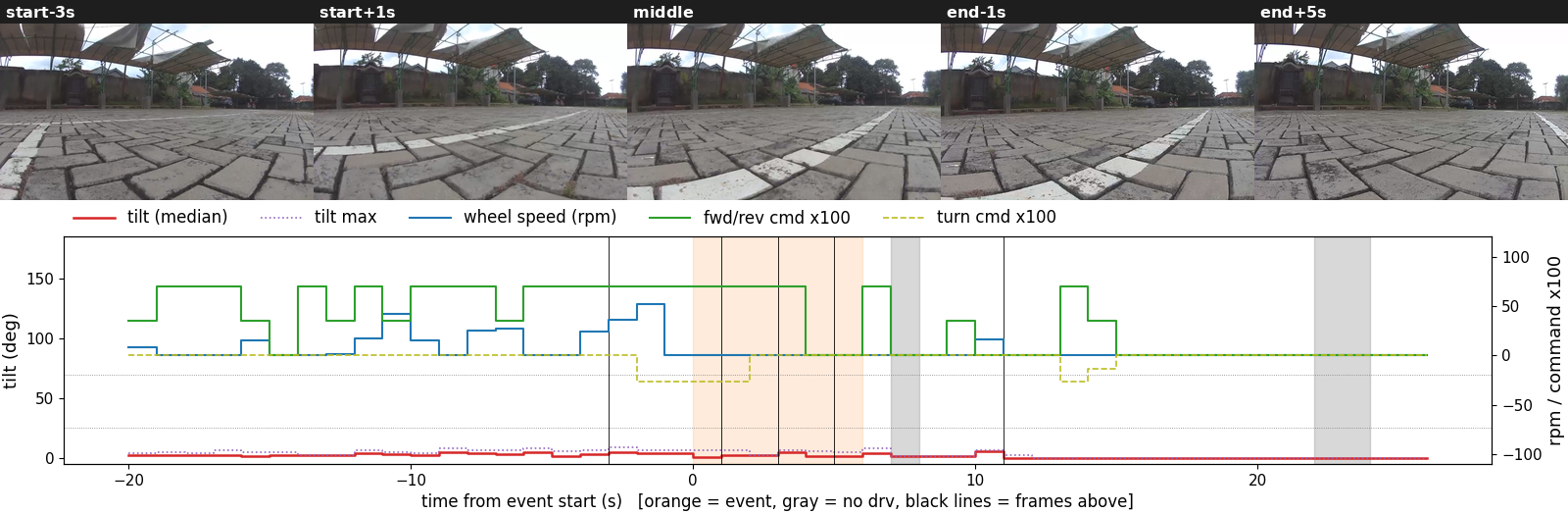}
\caption{Additional examples of  no-response events.}
\label{fig:app-nr}
\end{figure}

\begin{figure}[htb]
\centering
\includegraphics[width=0.9\linewidth]{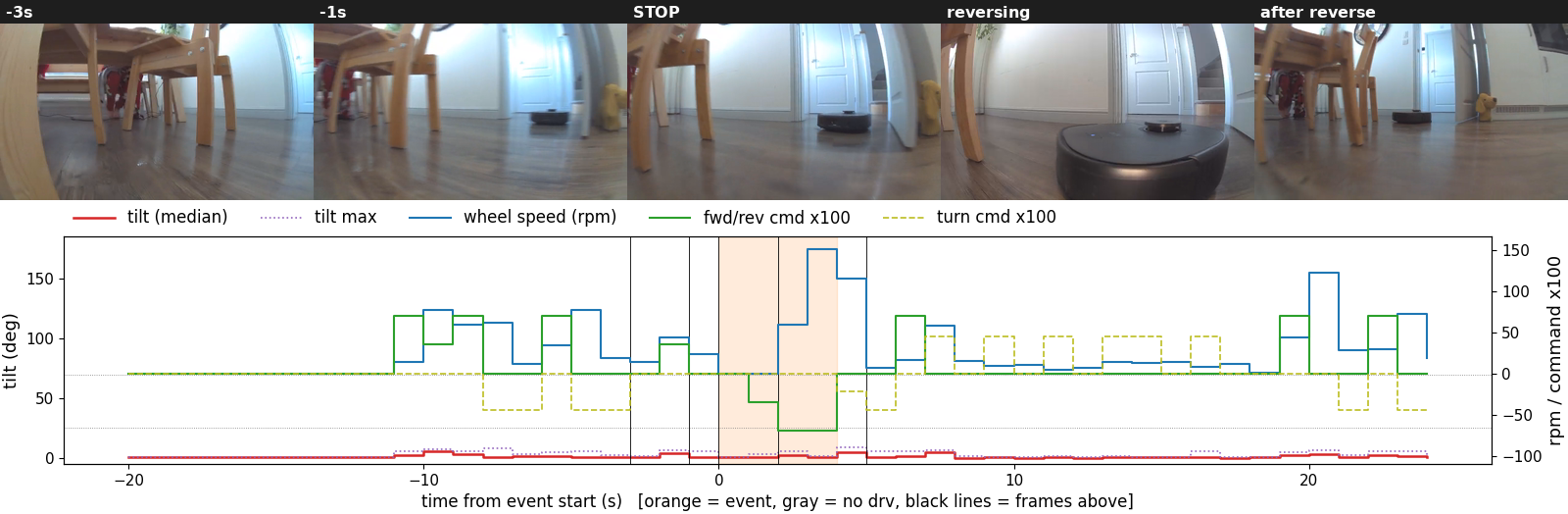}\\[3pt]
\includegraphics[width=0.9\linewidth]{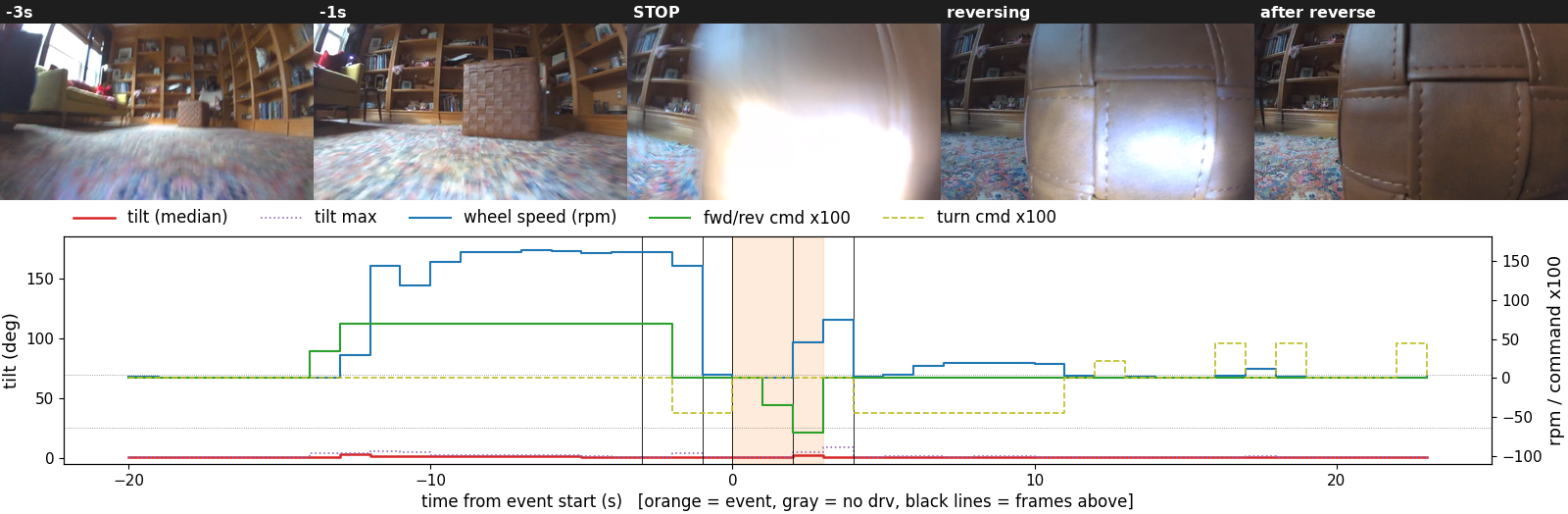}\\[3pt]
\includegraphics[width=0.9\linewidth]{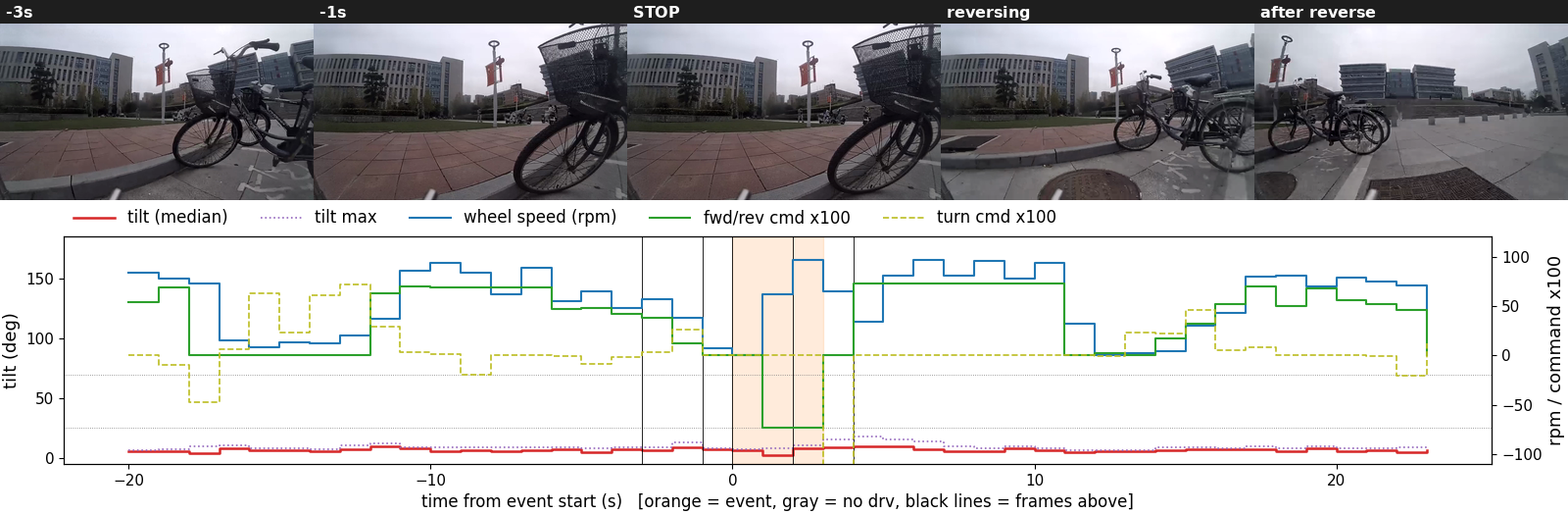}
\caption{Additional examples of  back-outs.}
\label{fig:app-backout}
\end{figure}

Figures~\ref{fig:app-flip}--\ref{fig:app-backout} show additional detected events. In each example, the
top row shows front-camera frames at key moments, and the bottom panel shows tilt (red; dotted purple:
per-second maximum), wheel speed (blue), and the forward/reverse (green) and turn (dashed olive) commands
scaled by 100. The orange interval marks the detected event, gray intervals mark missing wheel and command
data, and vertical lines mark the times of the frames above.

\setlength{\intextsep}{\savedintextsep}

\subsection{Trajectory and Multi-Traverse Annotation}
\label{app:trajectory_annotation}

\begin{table}[t]
\centering
\small
\caption{\textbf{Trajectory reliability tiers.}
Tiers characterize global positioning and local motion
reliability, determining eligibility for geographic
correspondence discovery.}
\label{tab:trajectory_tiers}
\renewcommand{\arraystretch}{1.12}
\setlength{\tabcolsep}{4pt}
\begin{tabular}{@{}lcc l@{}}
\toprule
\textbf{Tier} & \textbf{Global GPS} &
\textbf{Local Motion} & \textbf{Use} \\
\midrule
A & \checkmark & \checkmark & Primary matching \\
B & \checkmark & \ding{55} & Secondary discovery \\
C & \ding{55} & \checkmark & Local analysis \\
D & \ding{55} & \ding{55} & Excluded \\
\bottomrule
\end{tabular}
\end{table}

Figure~\ref{fig:multitraverse_views} shows camera frames from two visually verified Tier-A clusters (G01 and G02), confirming repeated visits to the same physical corridors beyond GPS alignment alone. Cluster G01 comprises five recordings across three dates spanning 364 days along a shared 103.7\,m route, while cluster G02 comprises five recordings across four dates spanning 121 days along a shared 30.3\,m route that captures ongoing construction changes.

\subsubsection{Geographic Coverage}
\label{app:geographic_coverage}

Named geographic locations are available for 133,826 sessions (83.58\%), spanning 56 countries and territories. Another 26,245 sessions lack usable GPS coordinates, while 52 have valid coordinates but no assigned geographic name. GPS-based lookup yields 526 distinct nearest-populated-place labels. These labels identify nearby populated places rather than independently verified administrative city boundaries.

\subsubsection{Trajectory Reconstruction Details}
\label{app:trajectory_reconstruction_details}

This section provides implementation details for the Reliability-Aware Trajectory Recovery (RATR) method introduced in Section~3.3 of the main paper. The optimization variables comprise planar positions $\mathbf{p}_i=(x_i,y_i)$, headings $\theta_i$, log wheel-scale parameters $s_b$, and time-varying compass biases $\beta_i$.

RATR combines fresh GPS constraints with wheel-derived displacements and available heading measurements. Consecutive repeated GPS coordinates are grouped into a single representative observation to avoid imposing redundant position constraints during motion. Heading constraints use validated compass observations and relative rotations estimated from gyroscope and differential-wheel measurements.

The optimization minimizes uncertainty-normalized measurement residuals with a Cauchy robust loss:
\begin{equation}
\begin{aligned}
\mathbf{z}^{*}
&= \arg\min_{\mathbf{z}}
\left[
\sum_{r\in\mathcal{R}_{\mathrm{obs}}}
\rho_{2.5}(r)
+
\sum_{r\in\mathcal{R}_{\mathrm{reg}}}r^2
\right],\\
\rho_c(r)
&=c^2\log\left(1+\frac{r^2}{c^2}\right).
\end{aligned}
\label{eq:ratr_objective}
\end{equation}
Here, $\mathbf{z}$ collects the optimization variables, $\mathcal{R}_{\mathrm{obs}}$ contains sensor-observation residuals, and $\mathcal{R}_{\mathrm{reg}}$ contains regularization and stationary-motion constraints.

We solve the objective using iteratively reweighted Levenberg--Marquardt optimization. Reconstruction reliability is assessed using sensor coverage, optimization convergence, and residual consistency. Estimates with insufficient support receive weaker reliability labels or are withheld. The resulting reliability tiers determine eligibility for geographic route matching.

\subsubsection{Multi-Traverse Coverage and Validation}
\label{app:multitraverse_coverage_validation}

Applying the matching procedure in Algorithm~\ref{alg:multitraverse} yields qualifying cross-date correspondences involving 61,444 sessions in 340 connected components. Table~\ref{tab:multitraverse_full} summarizes the processing coverage and correspondence counts. These counts describe geometric matches, rather than independently verified revisits.

\paragraph{Reliability and traversal direction.}
Among qualifying correspondences, 2.93\% link two Tier-A trajectories, 23.43\% link Tier-A and Tier-B trajectories, and 73.64\% link two Tier-B trajectories. The matcher supports both travel directions: 56.73\% of correspondences are in the same direction and 43.27\% are in opposite directions.

\paragraph{Minimum-overlap sensitivity.}
We vary the minimum shared-route length while keeping the spatial distance criteria fixed. Reducing the minimum overlap from 25\,m to 5\,m increases discovery coverage, yielding 98.33 million qualifying scored pair rows. Increasing it to 50\,m reduces this count to 23.06 million. These row counts characterize geometric discovery coverage and should not be interpreted as counts of visually verified revisits.

\begin{table}[t]
\centering
\small
\caption{\textbf{Full-corpus multi-traverse discovery.}
Qualifying pairs satisfy the geometric matching criteria.}
\label{tab:multitraverse_full}
\begin{tabular}{@{}lr@{}}
\toprule
\textbf{Measure} & \textbf{Count} \\
\midrule
Indexed sessions & 160,123 \\
Sessions with usable GPS coordinates & 133,878 \\
Sessions without usable GPS & 26,245 \\
Trajectories eligible for matching & 76,713 \\
Evaluated candidate rows & 111,514,352 \\
Cross-date candidate rows & 110,801,366 \\
\midrule
Strong correspondences & 23,021,116 \\
Partial correspondences & 30,013,426 \\
\textbf{Unique matched session pairs} & \textbf{53,034,542} \\
\midrule
Sessions with route matches & 61,444 \\
Connected components & 340 \\
\bottomrule
\end{tabular}
\end{table}

\raggedbottom
\paragraph{Matching validation.}
We visually evaluated 300 trajectory pairs with determinate labels and corresponding full-run matching measurements: 292 same-route pairs and eight different-route pairs. At the 25\,m minimum-overlap threshold, precision is 97.8\%, recall is 75.3\%, and F1 is 85.1\%.

Reducing the minimum overlap to 5\,m while retaining the same spatial criteria increases recall to 94.9\%, with 97.5\% precision and 96.2\% F1. Within this reviewed cohort, the lower threshold recovers 57 additional same-route pairs and introduces two additional false matches.

The evaluation pairs were purposively selected and contain few negative examples. These metrics therefore characterize performance within the reviewed cohort; they do not establish correspondence accuracy across the full corpus.

\par\medskip
\noindent\begin{minipage}[t]{\linewidth}
\fontsize{9}{10}\selectfont
\textbf{Evidence roadmap}\par\smallskip
\renewcommand{\arraystretch}{1.08}
\begin{tabular}{@{}>{\raggedright\arraybackslash}p{0.55\linewidth}@{\hspace{0.03\linewidth}}>{\raggedright\arraybackslash}p{0.42\linewidth}@{}}
\toprule
\textbf{Main takeaway} & \textbf{Supporting evidence} \\
\midrule
\textbf{New event annotations for robot tip-overs, back-outs, no-response events, and human interventions, together with links between repeated visits to the same locations, help researchers identify and study additional types of rare events in large-scale driving recordings.} &
Secs.~\ref{app:critical-events}--\ref{app:processing_coverage}, \ref{sec:suppl_label_checks}, and \ref{app:critical-event-examples}; Tables~\ref{tab:pipeline_coverage_summary} and \ref{tab:suppl_label_checks}; Figs.~\ref{fig:app-flip}--\ref{fig:app-backout}; Algs.~\ref{alg:imu}--\ref{alg:multitraverse}. \textbf{Background:} Secs.~\ref{app:dataset_overview}, \ref{app:dataset_availability}, and \ref{app:geographic_coverage}; Table~\ref{tab:session_keys}; Fig.~\ref{fig:environment_examples}. \\
\addlinespace[5pt]
\textbf{The probe trained on annotated flips with frozen V-JEPA~2 features reached 0.732 AUROC one second before onset, versus 0.574 for UniVid. In the training-size sweep, clip AUROC rose from 0.874 to 0.903, while one-second anticipation AUROC fell from 0.746 to 0.733.} &
Sec.~\ref{sec:suppl_probe}; Table~\ref{tab:anticipation} in the main paper; Table~\ref{tab:suppl_probe_table3}(b); Figs.~\ref{fig:suppl_probe_arch}--\ref{fig:suppl_timing}. In Table~\ref*{tab:anticipation}, the probe is cross-fitted by robot. UniVid uses released weights. \\
\addlinespace[5pt]
\textbf{The tested models often miss flips or raise false alarms, and warnings can arrive too early or too late. In the training-size sweep, the probe's event F1 rose from 0.134 to 0.141. BADAS-Open had higher benchmark mAUC and event F1 than the probe.} &
Secs.~\ref{app:timelines} and \ref{sec:suppl_probe}; Table~\ref{tab:suppl_probe_table3}(a,b); Figs.~\ref{fig:suppl_table3_timelines}--\ref{fig:suppl_table4_pairs} and \ref{fig:suppl_timing}; Table~\ref{tab:prediction_benchmark} in the main paper. \textbf{Background:} Secs.~\ref{app:protocol}--\ref{app:omnivla}; Table~\ref{tab:score_rates}; Figs.~\ref{fig:suppl_adapters}--\ref{fig:suppl_protocol}; Eq.~(\ref{eq:nav_adapter}). \\
\addlinespace[5pt]
\textbf{The tested models respond differently when the robot backs out: some lower their event scores, while others can keep them high throughout the maneuver.} &
Sec.~\ref{app:timelines}; Fig.~\ref{fig:suppl_table5_timelines}; Table~\ref{tab:backout_trends} in the main paper. FlowPilot uses He et al.'s sidewalk-navigation model (Sec.~B.4), correcting the citation in submitted Sec.~2. \\
\addlinespace[5pt]
\textbf{At the same location, the trained model usually gives higher flip scores to visits with a flip than to normal visits. This further shows that the model is responding to what is happening in the current video, rather than relying only on recognizing the location.} &
Sec.~\ref{sec:suppl_same_place}; Fig.~\ref{fig:suppl_place}. \textbf{Background:} Sec.~\ref{app:multi_traversal_algorithm}; the overview in Sec.~\ref{app:trajectory_annotation} and Secs.~\ref{app:trajectory_reconstruction_details}--\ref{app:multitraverse_coverage_validation}; Tables~\ref{tab:trajectory_tiers}--\ref{tab:multitraverse_full}; Alg.~\ref{alg:multitraverse}; Eq.~(\ref{eq:ratr_objective}). \\
\bottomrule
\end{tabular}
\par\smallskip
The trained model uses a frozen V-JEPA~2 video encoder with a trained prediction head. The same-location comparison uses videos ending when the flip begins, or at the corresponding time in a normal visit.
\end{minipage}
\par\medskip

\stopcontents[supp]


%% file: sec/suppl_table4.tex

\begin{figure*}[t]
\centering
\includegraphics[width=\textwidth]{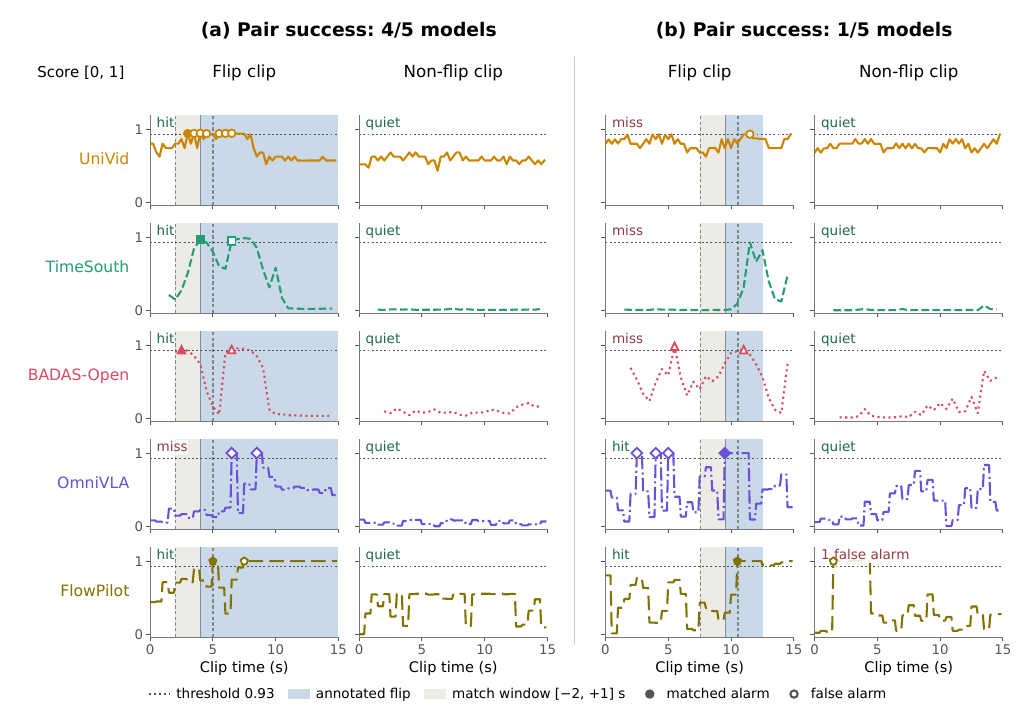}
\caption{\textbf{Within-group flip pairs for \cref{tab:multitraverse_pair_success}.}
Each pair is sampled from distinct sessions within a group: (a) at least three models succeed; (b) at most one succeeds.
Shading marks flip GT; filled/hollow marks denote matched/false alarms. Cell labels report clip outcomes.}
\label{fig:suppl_table4_pairs}
\end{figure*}

\paragraph{Within-group flip discrimination.}
\Cref{tab:multitraverse_pair_success} follows \cref{eq:within_group_pair_success}: within each group, a
positive--negative pair succeeds when the flip clip has at least one timely hit (further alarms are allowed)
and the non-flip clip has no alarm at all, and WPSR averages the fraction of successful pairs over groups with
equal weight. Groups follow session connectivity, so their clips need not show the same location.
Across groups, FlowPilot detects more flip clips than BADAS-Open (60.1\% vs.\ 43.5\%) but keeps fewer non-flip
clips alarm-free (41.7\% vs.\ 70.9\%), giving WPSRs of 0.261 and 0.285, respectively.
\Cref{fig:suppl_table4_pairs} illustrates representative successful and failed pairs.

%% file: figures/tikz/probe_arch.tex
\begin{tikzpicture}[font=\footnotesize, >={Stealth[length=3.5pt]},
    box/.style={draw=black!55, rounded corners=2pt, align=center, inner sep=3pt, minimum height=1.05cm,
                minimum width=2.15cm, fill=white},
    frozen/.style={box, fill=black!6},
    head/.style={box, draw=probeblue, fill=probeblue!8}]
  \definecolor{probeblue}{HTML}{2A78D6}\definecolor{flipred}{HTML}{E34948}
  \node[box] (clip) at (0,0) {3\,s of video\\16 frames};
  \node[frozen, right=0.55cm of clip] (enc) {V-JEPA~2 ViT-L\\\textit{frozen}};
  \node[box, right=0.55cm of enc] (tok) {2{,}048 tokens\\{\scriptsize $8\times16\times16$, 1{,}024-d}};
  \node[head, right=0.55cm of tok, minimum width=2.6cm] (mlp) {MLP on every token\\{\scriptsize LayerNorm, $1024{\to}4096{\to}1024{\to}1$}};
  \node[head, right=0.55cm of mlp] (pool) {log-sum-exp pool\\{\scriptsize minus $\log N$}};
  \node[right=0.4cm of pool, font=\normalsize] (s) {$s(t)$};
  \foreach \a/\b in {clip/enc, enc/tok, tok/mlp, mlp/pool, pool/s} \draw[->, black!70, line width=0.5pt] (\a) -- (\b);
  \draw[decorate, decoration={brace, amplitude=4pt}, probeblue!80!black] (mlp.north west) ++(0,0.08) -- ($(pool.north east)+(0,0.08)$)
    node[midway, above=4pt, font=\scriptsize] {trained head};
  \begin{scope}[shift={(-1.05,-2.15)}, x=0.43cm]
    \draw[black!70, ->] (0,0) -- (15.7,0) node[right, font=\scriptsize] {$t$ (s)};
    \foreach \t in {0,3,6,9,12,15} \draw[black!70] (\t,0) -- (\t,-0.08) node[below, font=\scriptsize] {\t};
    \fill[black!8] (0,0.12) rectangle (3,0.78);
    \node[black!55, font=\scriptsize] at (1.5,0.45) {no score};
    \foreach \e/\o in {3/0.12, 6.25/0.33, 9.5/0.54} \draw[probeblue, line width=0.6pt, fill=probeblue!12] (\e-3,\o) rectangle (\e,\o+0.2);
    \foreach \e in {3,6.25,9.5} \fill[probeblue] (\e,0.03) circle (1.6pt);
    \node[anchor=west, font=\scriptsize, black!75, align=left] at (10.0,0.5) {one score every 0.25\,s,\\from the 3\,s that end at $t$};
  \end{scope}
  \begin{scope}[shift={($(mlp.south west)+(0.35,-1.95)$)}]
    \foreach \f in {0,...,4} {
      \pgfmathsetmacro{\x}{\f*0.56}
      \ifnum\f=2
        \draw[flipred, fill=flipred!14, line width=0.7pt] (\x,0) rectangle +(0.46,0.5);
      \else
        \draw[probeblue, fill=probeblue!14, line width=0.6pt] (\x,0) rectangle +(0.46,0.5);
      \fi
      \node[font=\scriptsize, black!70] at (\x+0.23,0.25) {\f};
    }
    \node[anchor=west, font=\scriptsize, align=left, black!80] at (2.95,0.25)
      {robot folds: a clip from fold \textcolor{flipred}{2} is scored by\\the head trained on folds \textcolor{probeblue}{0, 1, 3, 4}};
  \end{scope}
\end{tikzpicture}

%% file: figures/tikz/same_spot.tex
\begin{tikzpicture}[font=\footnotesize, >={Stealth[length=3.5pt]}]
  \definecolor{flipred}{HTML}{E34948}\definecolor{peerviolet}{HTML}{6250D6}
  \coordinate (spot) at (2.3,1.15);
  \draw[black!40, dashed, line width=0.4pt] (spot) circle (0.85);
  \draw[peerviolet, line width=1pt, ->] (0.2,0.6) -- (4.5,1.5);
  \draw[peerviolet, line width=1pt, ->] (0.2,1.0) -- (4.5,1.9);
  \draw[flipred, line width=1.4pt] (0.2,0.8) -- ($(spot)+(0.42,0.09)$);
  \node[flipred, star, star points=5, star point ratio=2.2, fill=flipred, inner sep=1.5pt] at ($(spot)+(0.5,0.1)$) {};
  \draw[black, line width=0.9pt] ($(spot)+(-0.09,-0.09)$) -- ($(spot)+(0.09,0.09)$) ($(spot)+(-0.09,0.09)$) -- ($(spot)+(0.09,-0.09)$);
  \node[anchor=north, black!75] at ($(spot)+(0,-0.13)$) {spot};
  \node[anchor=north, black!50] at ($(spot)+(0,-0.87)$) {10\,m};
  \draw[flipred, line width=1.4pt] (5.0,1.85) -- (5.4,1.85);
  \node[anchor=west] at (5.45,1.85) {flip run};
  \node[flipred, star, star points=5, star point ratio=2.2, fill=flipred, inner sep=1.2pt] at (5.2,1.35) {};
  \node[anchor=west] at (5.45,1.35) {fall starts};
  \draw[peerviolet, line width=1pt] (5.0,0.85) -- (5.4,0.85);
  \node[anchor=west] at (5.45,0.85) {other days};
  \begin{scope}[shift={(1.6,-2.45)}, x=1.2cm]
    \foreach \y/\c/\lab in {1.35/flipred/{flip run}, 0.8/peerviolet/{other day}, 0.25/peerviolet/{other day}} {
      \fill[\c!18, draw=\c, line width=0.6pt] (0,\y-0.17) rectangle (3,\y+0.17);
      \node[anchor=east, inner sep=3pt] at (0,\y) {\lab};
    }
    \node[flipred, star, star points=5, star point ratio=2.2, fill=flipred, inner sep=1.2pt] at (3,1.35) {};
    \draw[black!55, dashed, line width=0.5pt] (2,-0.05) -- (2,1.62);
    \node[anchor=south, black!75] at (2,1.62) {at the spot};
    \draw[black!70] (0,-0.12) -- (3,-0.12);
    \foreach \t/\l in {0/{$-3$\,s}, 2/{$-1$\,s}, 3/{onset}} \draw[black!70] (\t,-0.12) -- (\t,-0.19) node[below] {\l};
    \draw[decorate, decoration={brace, amplitude=3pt}, black!60] (3.25,1.55) -- (3.25,0.05)
      node[midway, right=4pt, align=left] {same 3\,s,\\same model};
  \end{scope}
\end{tikzpicture}